\documentclass[compsoc,conference,a4paper,10pt,times]{IEEEtran}
\IEEEoverridecommandlockouts
\usepackage{cite}
\usepackage{amsmath,amssymb,amsfonts}
\usepackage{algorithmic}
\usepackage{graphicx}
\usepackage{textcomp}
\usepackage{bmpsize}
\usepackage{xcolor}
\usepackage{lipsum}
\usepackage[colorlinks=true,urlcolor=black]{hyperref}

\usepackage{hyperref}
\usepackage{amsmath}
\usepackage{amssymb}
\usepackage{amsthm}
\usepackage{comment}
\usepackage{booktabs}
\usepackage{orcidlink}
\usepackage{algorithm}
\usepackage{algorithmic}
\usepackage{multirow}
\usepackage{xurl}

\newcommand{\lorenzo}[1]{\textcolor{purple}{#1}}

\newtheorem{theorem}{Theorem}
\newtheorem{lemma}{Lemma}
\newtheorem{corollary}{Corollary}

\def\BibTeX{{\rm B\kern-.05em{\sc i\kern-.025em b}\kern-.08em
    T\kern-.1667em\lower.7ex\hbox{E}\kern-.125emX}}
\begin{document}
\newtheorem{definition}{Definition}

\title{Towards Certified Robustness of Feature-Engineered Malware Detectors via Randomized Smoothing}

\author{
    \IEEEauthorblockN{
        Hamid Bostani,
        Mashal Zainab,
        Karim Tit,
        Lorenzo Cazzaro,
        and Maxime Cordy
    }
    \IEEEauthorblockA{
        \textit{Interdisciplinary Centre for Security, Reliability and Trust (SnT)} \\
        \textit{University of Luxembourg} \\
        Luxembourg \\
        \{hamid.bostani, mashal.zainab, karim.tit, lorenzo.cazzaro, maxime.cordy\}@uni.lu
    }
}

\maketitle

\begin{abstract}
Machine learning has revolutionized malware detection, but it has also
introduced new security concerns in the face of adversarial evasion attacks.
Existing defenses typically offer only empirical robustness, limiting
their reliability against unseen attacks. Certified robustness addresses
this limitation by providing formal guarantees under a specified threat
model.
Although certified robustness has been explored for malware detection,
existing approaches primarily target end-to-end byte-level classifiers,
leaving feature-engineered detectors largely unexplored.
In this work, we propose a randomized smoothing framework for certified
robustness of feature-engineered Windows malware detectors.
Building upon deletion-based randomized smoothing, our approach uses
non-uniform deletion to bias smoothing toward feasible executable
modifications and validation-aware smoothing to exclude structurally invalid variants from smoothed classification.
We evaluate these design choices across three classifier architectures
using hard and soft voting and establish formal guarantees under a
restricted deletion setting. Under this setting, the smoothed classifiers
retain near-clean accuracy or improve upon vanilla accuracy, achieving certified
radii of up to $6{,}660$ and $9{,}054$ safe byte edits under hard and
soft voting, respectively. Our framework also substantially reduces the attack success
rate of a state-of-the-art problem-space evasion attack by up to
approximately $50\%$, depending on the classifier architecture.
\end{abstract}


\section{Introduction}
Malicious software (malware) remains one of the most pervasive and damaging cyber threats, continuously evolving to evade existing detection mechanisms. To keep pace with this evolution, machine learning (ML) has become a cornerstone of modern malware detection due to its ability to learn complex patterns and generalize beyond known malware families, making it particularly effective against previously unseen (zero-day) malware. Despite their success, ML-based malware detectors remain vulnerable to adversarial evasion attacks, where carefully crafted adversarial examples, referred to as \emph{adversarial malware}, fool the detector into making incorrect predictions.

Over the past decade, numerous defenses have been proposed to improve the robustness of malware detectors against evasion attacks~\cite{grosse2017adversarial,aldujaili2018adversarial,
lucas2023adversarial,bostani2025levelup,demontis2019yes,incer2018adversarially,fleshman2018nonnegative,bostani2024effectiveness,zainab2026breaking}. However, their effectiveness is typically demonstrated only through empirical evaluations against a limited set of attacks. Consequently, the resulting \emph{empirical robustness} is inherently attack-dependent and may overestimate a model's true robustness. As a result, such defenses provide no guarantees beyond the attacks considered during evaluation, limiting their reliability in security-critical applications. To overcome these limitations, the ML community has increasingly turned to \emph{certified robustness}, which provides formal guarantees that a model's prediction remains unchanged under all perturbations defined by a given threat model.

Recent studies have begun exploring certified robustness for malware detection
through smoothing techniques, including randomized
smoothing~\cite{huang2023rsdel} and de-randomized
smoothing~\cite{gibert2026certified,saha2024drsm}. However, existing approaches suffer from several limitations. Their certification is often restricted by either narrow threat models~\cite{gibert2026certified,saha2024drsm}, such as contiguous patch modifications, or limited certified radii~\cite{huang2023rsdel}, which reduces their practical applicability against realistic malware evasion attacks. Furthermore, existing certified malware detectors have been developed almost exclusively for end-to-end byte-level classifiers. In contrast, many practical malware detection systems rely on feature-engineered representations, such as EMBER~\cite{anderson2018ember} for Windows malware and DREBIN~\cite{arp2014drebin} for Android malware, due to their efficiency, interpretability, and strong predictive performance. Despite their widespread adoption in both academia and industry, certified robustness for feature-engineered malware detectors remains largely unexplored.

To bridge these gaps, we propose a novel randomized smoothing framework for certified feature-engineered Windows malware detection with two complementary components. Our framework follows a problem-space-first perspective,
where we characterize feasible perturbations based on
Portable Executable (PE)-specific structural constraints and
apply smoothing in the problem space before feature extraction. 
Specifically, we first introduce a non-uniform randomized deletion strategy aimed at biasing the perturbation process toward feasible perturbations, i.e., mutations that can preserve structural validity. Building upon deletion-based randomized smoothing~\cite{huang2023rsdel}, our approach exploits deletion to enable certification against different types of byte-level edits within a specified
threat model. Unlike uniform deletion, which can generate invalid executable files that cannot be meaningfully processed by the feature extraction pipeline, our strategy shifts the deletion focus toward PE-specific mutable regions, such as section slack and overlay, where modifications are more likely to preserve executable validity.
Second, we introduce a validation-aware smoothing mechanism that excludes structurally invalid variants from the Monte Carlo (MC) estimation and considers only variants that pass structural validation for smoothed classification. Our framework supports both hard and soft voting, allowing smoothed predictions to be estimated from either
discrete class predictions or continuous classifier scores.




We systematically evaluate the impact of deletion strategy,
validation policy, voting strategy, and smoothing parameters.
For the certification proof, we consider a more restricted setting that yields a \emph{tractable} and \emph{sound} robustness
guarantee. In this setting, deletion is confined to the slack space
of the last PE section followed by the overlay. These restricted
regions are also targeted by practical problem-space
attacks~\cite{zainab2026breaking}, making the restricted
threat model relevant to realistic malware modifications.

We evaluate our framework across three classifier architectures:
a deep neural network (DNN), a linear support vector machine (SVM),
and a soft decision tree (SDT).
Overall, our framework shows that incorporating PE-specific structural
information into the smoothing process is important for obtaining meaningful
smoothed predictions from feature-engineered Windows malware detectors.
Our results show that uniform deletion across the entire file, as employed in
RS-Del~\cite{huang2023rsdel}, is poorly suited to feature-engineered
Windows malware detectors, even when soft voting is employed.
In contrast, PE-aware non-uniform deletion improves classification
accuracy and structural validity while substantially reducing
byte- and feature-level perturbations.
The effectiveness of validation and voting strategies depends on
the classifier architecture and smoothing configuration.
Under restricted smoothing, our framework largely preserves or
even improves vanilla classification accuracy while achieving certified radii of up to $6{,}660$ and $9{,}054$ safe byte
edits with hard and soft voting, respectively.
Beyond formal guarantees, PE-aware randomized smoothing also
improves empirical evasion robustness against
MAB-Malware~\cite{song2022mab}, a state-of-the-art problem-space
evasion attack, reducing its attack success rate by up to
approximately $50\%$, depending on the classifier architecture.

The main contributions of this work are summarized as follows:

\begin{itemize}
\item We adapt randomized smoothing for feature-engineered malware
detection using a problem-space-first framework that incorporates
PE-specific structural constraints directly into the perturbation
process.

\item We design a non-uniform deletion mechanism that concentrates
perturbations on mutable regions of the executable, along with a
validation-aware estimator that excludes structurally invalid variants
from the MC estimate, supporting both hard and soft voting
~(\S\ref{sec:nonuniform}--\ref{subsec:restricted_non_uniform}).

\item We prove a formal robustness certificate under a restricted
deletion setting confined to the slack space of the last PE section
and the overlay, covering both hard and soft voting
~(\S\ref{subsec:fromal_proof_restricted}).

\item We systematically evaluate smoothing design choices,
classification performance, and certified and empirical robustness
across three classifier architectures~(\S\ref{sec:experiments}).

\item We release our artifact\footnote{\url{https://anonymous.4open.science/r/certified-feature-engineered-malware-detection-2279}}
to support reproducible and extensible certified robustness for
feature-engineered malware detectors.
\end{itemize}

\section{Related Work}
\label{sec:related_work}

\noindent{\textbf{Adversarial malware.}}
Evasion attacks against ML malware detectors were first studied in the feature
space~\cite{biggio2013evasion}. Since feature vectors cannot, in general, be
mapped back to programs~\cite{pierazzi2020intriguing}, such attacks may produce
vectors that no real program can realize. Later work therefore moved to the
problem space, where attackers modify programs while preserving validity and
functionality~\cite{srndic2014practical,pierazzi2020intriguing}. For Windows PE
files, attacks append bytes to the file~\cite{kolosnjaji2018adversarial}, fill
section slack~\cite{kreuk2018deceiving}, modify headers
~\cite{demetrio2019explaining,demetrio2021adversarial}, inject new sections
~\cite{demetrio2021functionality}, or rewrite code~\cite{lucas2021malware}.
Query-based attacks combine several such modifications
~\cite{anderson2018learning,song2022mab}.
Among these regions, the overlay and section slack are commonly used
because the loader ignores their content, allowing modifications that preserve
executability~\cite{aryal2023exploiting,song2022mab}. Our restricted
certificate targets these regions, covering insertions, deletions, and
substitutions in the slack of the last section followed by the overlay, regardless of the attack.

 
\noindent{\textbf{Empirical defenses.}}
Most defenses for malware detectors are evaluated empirically, including
adversarial training~\cite{grosse2017adversarial,aldujaili2018adversarial,
lucas2023adversarial,bostani2025levelup,bostani2024effectiveness}, constrained-weight models
~\cite{demontis2019yes,incer2018adversarially,fleshman2018nonnegative}, and
adversarial-example detectors~\cite{bostani2025levelup}. Their robustness is
typically limited to the attacks considered during evaluation, and several
defenses have subsequently been evaded: Sec-SVM~\cite{demontis2019yes} by a
problem-space attack~\cite{pierazzi2020intriguing}, and PAD~\cite{li2024pad}
by a new attack~\cite{jafari2026evaluating}. Adversarial training gains also
often fail to transfer to unseen attacks
~\cite{bostani2024effectiveness,zainab2026breaking}, consistent with findings
in broader adversarial ML~\cite{athalye2018obfuscated,tramer2020adaptive}.
Certified robustness removes this dependence on specific attacks.

 
\noindent{\textbf{Certified robustness.}} Verification methods~\cite{katz2017reluplex,wong2018provable} require full access
to the model and usually certify feature-space norm balls. Randomized
smoothing~\cite{lecuyer2019certified}, in contrast, works with any base
classifier and has been extended to discrete inputs through random flips and
ablation~\cite{lee2019tight,bojchevski2020efficient}, as well as to text
through random substitutions and masking~\cite{ye2020safer,zeng2023certified}.
Insertions and deletions are more challenging because they shift positions.
RS-Del~\cite{huang2023rsdel} and its text extensions
~\cite{huang2024certed,huang2025adaptdel} address this challenge through
random deletion and a longest common subsequence (LCS) argument.
These text extensions implicitly assume that perturbed samples
remain valid inputs to the base classifier. While this assumption
naturally holds for classifiers operating directly on byte or token
sequences, arbitrary deletions in PE files may violate structural
constraints and compromise feature extraction. Our proposed
non-uniform deletion strategy (\S\ref{sec:nonuniform}) and validation
step (\S\ref{sec:validation}) address this gap. Moreover, RS-Del aggregates the hard votes of the base classifier.
Soft voting, which averages class scores instead, has been used to attack and
train smoothed classifiers~\cite{salman2019provably,ZhaiDHZGRH020} and has been
certified under Gaussian noise~\cite{ZhaiDHZGRH020,Kumar0FG20}.
In our work, we use soft voting across all evaluated smoothing settings and extend the
deletion certificate of RS-Del to soft voting under the restricted setting
(\S\ref{subsec:pe-certified-robustness}).

One challenge of our randomized deletion approach is that the deletion
probabilities are input-dependent. Input-dependent noise can invalidate a
certificate~\cite{sukenik2022intriguing} and therefore requires additional
conditions for soundness~\cite{alfarra2022data,sun2026dual}. The closest work,
AdaptDel~\cite{huang2025adaptdel}, makes the RS-Del deletion rate depend on
the input length, but uses a single rate for all tokens. We instead assign
deletion probabilities to individual bytes according to PE structure, with
soundness ensured because safe edits preserve this structure (see
Lemma~\ref{lem:safe-edits} in \S\ref{subsec:fromal_proof_restricted}). More
broadly, some works certify realistic transformations,
such as image rotations~\cite{fischer2020certified,li2021tss} and
network-traffic changes~\cite{yan2025certta}. We share this goal, but target
executables, where every modified file must remain valid and functional.

\noindent{\textbf{Certified malware detection.}}
Existing certified malware detectors mostly target end-to-end models operating
on raw bytes. RS-Del~\cite{huang2023rsdel} certifies MalConv under edit
distance, while DRSM~\cite{saha2024drsm} and Gibert et
al.~\cite{gibert2023certified,gibert2026certified} split files into windows or
chunks and certify against contiguous patch, append, and injection attacks.
These methods can classify partial byte sequences, whereas feature extractors
generally require a valid PE file; DRSM therefore leaves
feature-extraction-based models out of scope. Our results
confirm this limitation: with uniform deletion, no sampled variant is a valid
PE and smoothed accuracy drops to chance (see Tables~\ref{tab:dnn_ablation},
\ref{tab:svm_ablation}, and \ref{tab:sdt_ablation} and \S\ref{sec:smoothing_design_ablation}, respectively). Moreover, the certified
neighborhood of RS-Del can contain invalid executables~\cite{huang2023rsdel}. In our restricted setting, the certified neighborhood
contains only realizable modifications, while the protected headers and code
are never deleted, allowing a high deletion probability without disrupting
feature extraction.

Limited attention has been given to certified robustness
for feature-engineered malware detectors.
Robinette et al.~\cite{robinette2024case} apply formal verification
techniques to neural networks trained on PE feature vectors.
However, their approach relies on the internal structure
of neural networks, limiting its applicability to other classifier
architectures. Moreover, their guarantees are confined to the
feature space, without formally linking certified regions to
feasible problem-space modifications (\S\ref{subsec:ps-fs}). Monotonic
detectors~\cite{incer2018adversarially,gimenez2025certifiably}, in contrast,
are robust to arbitrary numbers of additions, but require monotonic features
and classifiers, excluding common features such as byte histograms and often
reducing accuracy.

To the best of our knowledge, our framework is the first to certify
feature-engineered Windows malware detectors against realizable problem-space modifications
without constraints on the features or the model.

\section{Background}

\subsection{Randomized Smoothing}
\label{subsec:randomized-smoothing}

Randomized smoothing~\cite{cohen2019certified} transforms a base classifier into a smoothed classifier, recasting the intractable problem of certifying robustness against adversarial examples---inputs intentionally perturbed to induce misclassification---as a distributional stability problem in which the smoothed class probabilities or scores at the original input and at any sufficiently nearby adversarial input remain close enough that the predicted class is unchanged under the perturbation. To this end, the approach averages predictions under a randomized perturbation distribution. In the standard \emph{hard-voting} formulation, each perturbed input contributes a vote for the class predicted by the base classifier. Let $F:\mathcal{X}\rightarrow\mathcal{Y}$
be a deterministic classifier, referred to as the base classifier, where $\mathcal{X}$ denotes the input space and $\mathcal{Y}$ denotes the set of class labels. Let $\mathcal{D}(x)$ denote a perturbation distribution centered at an input $x$. For each class $y\in\mathcal{Y}$, the smoothed class probability is defined as
\begin{equation}
p_y(x)
=
\Pr_{Z\sim\mathcal{D}(x)}
\left[
F(Z)=y
\right].
\end{equation}
The corresponding smoothed classifier is
\begin{equation}
f(x)
=
\arg\max_{y\in\mathcal{Y}}
p_y(x).
\label{eq:rs-smoothed-classifier}
\end{equation}

A randomized smoothing certificate relates the class probability at an input $x$ to the class probability at an adversarially perturbed input $x'$. The resulting robustness guarantee depends on the perturbation distribution and the threat model. In particular, a certificate establishes that the prediction of the smoothed classifier remains unchanged for every adversarial input within a specified neighborhood of $x$.

In practice, the exact class probability $p_y(x)$ is generally intractable and must be estimated using MC sampling.
Given $N$ independent samples $Z_1,\ldots,Z_N\sim\mathcal{D}(x)$,
the empirical class probability is
\begin{equation}
\widehat{p}_y(x)
=
\frac{1}{N}
\sum_{i=1}^{N}
\mathbf{1}
\left\{
F(Z_i)=y
\right\},
\label{eq:rs-empirical-probability}
\end{equation}
where $\mathbf{1}\{\cdot\}$ is the indicator function, which equals one when its argument is true and zero otherwise. Each sample thus casts a vote for the class predicted by $F$ and $\widehat{p}_y(x)$ is the fraction of votes for class $y$. Since the votes are Bernoulli variables, a binomial confidence interval, such as the Clopper--Pearson interval~\cite{cohen2019certified}, can then be used to obtain a statistically valid lower bound on the true class probability. If this lower bound has coverage of at least $1-\alpha$, where $\alpha$ is the prescribed failure probability, the resulting certificate holds with a failure probability of at most $\alpha$.

\noindent{\textbf{Soft voting.}}
Soft voting aggregates the class scores produced by the model underlying $F$, rather than its predicted labels. Let $\sigma_y(z)\in[0,1]$ denote the score assigned to class $y$ for an input $z$, such as a softmax output, with $\sum_{y\in\mathcal{Y}}\sigma_y(z)=1$. Each vote $\mathbf{1}\{F(Z_i)=y\}$ in Equation~\eqref{eq:rs-empirical-probability} is replaced by the score $\sigma_y(Z_i)$, retaining information about the strength of each prediction. The resulting \emph{smoothed class score} is the expected score of class $y$ under the perturbation distribution, estimated by the \emph{empirical class score}:
\begin{equation}
\begin{aligned}
p_y(x)&=\mathbb{E}_{Z\sim\mathcal{D}(x)}\left[\sigma_y(Z)\right],\\
\widehat{p}_y(x)&=\frac{1}{N}\sum_{i=1}^{N}\sigma_y(Z_i).
\end{aligned}
\label{eq:rs-soft-voting}
\end{equation}
Here, $p_y(x)$ averages the scores of perturbed inputs and generally differs from the original score $\sigma_y(x)$. Hard voting is recovered by taking $\sigma_y(z)=\mathbf{1}\{F(z)=y\}$. Both voting schemes can use the decision rule in Equation~\eqref{eq:rs-smoothed-classifier}, or a threshold in binary classification: predict class $1$ when $p_1(x)\ge\theta$. Taking $\theta=1/2$ recovers the argmax rule, with ties assigned to class $1$.

Since soft scores are generally not Bernoulli variables, the Clopper--Pearson interval does not apply directly to $\widehat{p}_y(x)$. Instead, a confidence bound for the mean of a bounded random variable is used, such as the empirical Bernstein bound~\cite{MaurerP09}.

Both voting schemes require repeated evaluations of the base
classifier to estimate the smoothed prediction. This introduces
computational overhead, particularly when many samples are needed
for certification~\cite{cohen2019certified,huang2023rsdel}.

\subsection{RS-Del: Edit Distance Robustness
Certificate}
\label{subsec:rsdel}

RS-Del~\cite{huang2023rsdel} applies randomized smoothing to discrete sequences by randomly deleting sequence elements and aggregating hard votes. The central idea is to generate many randomly deleted versions of an input and use the resulting distribution of classifier predictions as the smoothed classifier. Although the smoothing operation consists only of deletions, RS-Del uses an LCS argument to establish robustness against a broader class of sequence edits, including insertions, deletions, and substitutions.

Under the hard-voting formulation of RS-Del, the smoothed class probability $p_y(x)$ is the probability that the base classifier predicts class $y$ on a randomly deleted version of $x$:
\begin{equation}
p_y(x)
=
\Pr_{Z\sim\mathcal{D}_{p_{\mathrm{del}}}(x)}
\left[
F(Z)=y
\right].
\label{eq:rsdel-class-probability}
\end{equation}
where $p_\mathrm{del}$ denotes the deletion probability. The certification guarantee covers a Levenshtein neighborhood of radius $r$ around $x$, defined as
\begin{equation}
\mathcal{N}_r(x)
=
\left\{
x':d_{\mathrm{Lev}}(x,x')\le r
\right\}.
\label{eq:rsdel-neighborhood}
\end{equation}

The key technical ingredient in the RS-Del certification is an LCS between the original input $x$ and an adversarial input $x'$. The LCS provides a common subsequence through which deletion outcomes from the two inputs can be coupled. This coupling allows the class probability at the adversarial input to be related to the class probability at the original input.
Let $y=f(x)$ denote the class predicted by the smoothed classifier at the original input $x$, and define
\begin{equation}
\mu_y
=
p_y(x)
=
\Pr_{Z\sim\mathcal{D}_{p_{\mathrm{del}}}(x)}
\left[
F(Z)=y
\right].
\label{eq:rsdel-mu}
\end{equation}
For an adversarial input $x'$, $p_y(x')$ is evaluated over random deletions of $x'$ itself, whereas $\mu_y=p_y(x)$ refers to random deletions of the original input $x$. The RS-Del coupling argument establishes that, for every $x'\in\mathcal{N}_r(x)$,
\begin{equation}
p_y(x')
\ge
\mu_y-1+p_{\mathrm{del}}^r.
\label{eq:rsdel-uniform-bound}
\end{equation}

For binary classification, the predicted class remains certified within radius $r$ whenever the lower bound in Equation~\eqref{eq:rsdel-uniform-bound} remains strictly greater than the decision threshold:
\begin{equation}
\mu_y-1+p_{\mathrm{del}}^r
>
\frac{1}{2}.
\label{eq:rsdel-cert-condition}
\end{equation}
This condition yields the corresponding certified radius by solving for the largest integer $r$ satisfying the inequality. To see more details about RS-Del, and its robustness certification proof, see Appendix \S\ref{app:rsdel}. 

It is noteworthy that directly applying RS-Del to feature-engineered Windows malware detectors is not straightforward. Its uniform deletion mechanism can aggressively modify arbitrary bytes, producing files that are no longer recognized as valid PE files and cannot be meaningfully processed by the feature extraction pipeline. This motivates a deletion mechanism that accounts for the structural constraints of executable files.

\section{Challenges of Certified Robustness in the Malware Domain}
\label{sec:challenges}

Applying certified robustness to malware detection, especially to feature-engineered detectors, raises several fundamental challenges that motivate our investigation.

\noindent\textbf{Challenge~1: Limited certified modification radii.}
Smoothing-based certification methods such as RS-Del~\cite{huang2023rsdel} may certify robustness against only a limited number of input modifications. Such a small radius can limit the practical significance of a certificate when meaningful malware evasion may require substantially more modifications. This raises the challenge of obtaining certified guarantees over a sufficiently large perturbation space.

\noindent\textbf{Challenge~2: Realizability of certified adversarial perturbations.}
Certification performed directly in feature space may allow arbitrary feature-vector perturbations that do not correspond to valid executable files. Because the mapping between executables and their feature representations is not bijective~\cite{pierazzi2020intriguing}, many feature-space perturbations have no realizable counterpart in the problem space. A natural way to address this challenge is to define adversarial perturbations in the problem space and then map the resulting modified executables to their feature representations for classification. However, this shift from feature space to problem space introduces an additional challenge for feature-engineered malware detectors.

\noindent\textbf{Challenge~3: Incorporating problem-space constraints
into certification.}
Feature-engineered malware detectors operate on representations
extracted from executable files, whereas the constraints
governing feasible adversarial modifications, such as semantic
preservation and plausibility~\cite{pierazzi2020intriguing}, are
defined in the problem space. For PE files, structural validity
and functionality preservation are particularly important constraints.
Therefore, problem-space certification requires accounting for
the relevant constraints when defining the certified threat model
and generating perturbed variants for feature extraction.

Together, these challenges call for certification approaches that can provide meaningful robustness guarantees while bridging the gap between realizable problem-space modifications and the feature representations used by malware detectors.

\section{Proposed Framework}
\label{sec:method}

To address the challenges identified in \S\ref{sec:challenges}, we propose a framework based on random-deletion smoothing~\cite{huang2023rsdel} to provide meaningful robustness guarantees for feature-engineered malware detectors. Our approach follows a problem-space-first perspective: we characterize feasible perturbations using PE-specific structural constraints and transfer this characterization to the feature space where the detector operates. This could address Challenges~2 and~3. Moreover, focusing certification on feasible perturbations rather than a broader perturbation space may also help obtain a more meaningful certified radius, as motivated by Challenge~1. The proposed framework consists of two complementary components:

\begin{itemize}
\item \textbf{Non-uniform deletion.} We introduce a PE-aware deletion distribution that assigns different deletion probabilities to different byte positions, increasing the likelihood that generated inputs remain meaningful for feature extraction while focusing perturbations on regions that can accommodate realizable modifications.

\item \textbf{Validation.} Because non-uniform deletion does not guarantee structural validity, we validate generated variants against PE structural constraints before using them for MC estimation.
\end{itemize}

The proposed framework supports both hard and soft voting
for aggregating classifier outputs over the generated variants.
Together, these components provide the basis for meaningful
robustness certification. To establish a formal guarantee, we
further restrict the non-uniform deletion component so that PE
structural validity, executability, and functionality
are preserved under the safety assumptions of the
restricted setting; our formal robustness proof is developed
under this restricted setting.

The remainder of this section formalizes the problem setting (\S\ref{sec:overview}), describes the proposed deletion and validation mechanisms(\S\ref{sec:nonuniform}-\S\ref{subsec:restricted_non_uniform}), and presents the formal robustness certification (\S\ref{subsec:fromal_proof_restricted}-\S\ref{subsec:ps-fs}).

\subsection{Problem Definition}
\label{sec:overview}

We consider the problem of certifying the robustness of feature-engineered malware detectors against realistic evasion attacks, i.e., adversarial ML attacks that satisfy problem-space constraints~\cite{pierazzi2020intriguing}, such as preserving executability and functionality. Let $\mathcal{X}$ denote the space of Windows PEs, and let $\mathcal{Y}=\{0,1\}$ denote the set of class labels, where $1$ and $0$ represent malware and benign software, respectively. A feature-engineered malware detector consists of a feature extraction function $\phi:\mathcal{X}\rightarrow\mathbb{R}^{d}$, which maps an executable to a $d$-dimensional feature representation, and a classifier $h:\mathbb{R}^{d}\rightarrow\mathcal{Y}$. The resulting detector is $F=h\circ\phi$, so that the prediction for an executable $x\in\mathcal{X}$ is $F(x)=h(\phi(x))$.
For soft voting, let $\sigma(x)\in[0,1]$ denote the malware
score computed from $\phi(x)$ by the model underlying $h$;
for hard voting, $\sigma(x)=F(x)$. In both cases, the class scores are
$\sigma_1(x)=\sigma(x)$ and $\sigma_0(x)=1-\sigma(x)$.

In the malware domain, certifying robustness against
realizable adversarial perturbations is particularly
challenging because PE files are highly structured objects. Admissible modifications must preserve structural validity,
executability, and functionality while remaining compatible
with the feature extraction pipeline. Consequently, in this context, both perturbation generation and robustness certification must explicitly account for problem-space constraints. Specifically, in this study, our objective is to certify the robustness of the detector against \emph{realizable} adversarial inputs within a given Levenshtein radius. Let
\begin{equation}
\mathcal{A}_r(x)
=
\left\{
x' :
d_{\mathrm{Lev}}(x,x')\leq r,\;
\Psi(x')=1
\right\},
\end{equation}
where $d_{\mathrm{Lev}}(x,x')$ denotes the Levenshtein distance between the original input $x$ and the adversarial input $x'$, and $\Psi(x')=1$ indicates that $x'$ is a structurally valid and executable PE file that preserves the functionality of $x$. The desired certification statement is therefore
\begin{equation}
f(x')=f(x)
\qquad
\forall x'\in\mathcal{A}_r(x),
\label{eq:realizable-certification}
\end{equation}
where $f$ denotes the smoothed classifier obtained by aggregating the outputs of the base detector over randomly perturbed variants generated by the randomized deletion mechanism, using either hard or soft voting.

\subsection{Input-dependent Non-uniform Randomized Deletion}
\label{sec:nonuniform}

Randomized smoothing derives its robustness guarantee from the distribution used to generate perturbed inputs. The existing deletion-based randomized smoothing method~\cite{huang2023rsdel} uses a uniform deletion probability, assigning the same probability to every sequence element. Such a distribution does not account for the structural heterogeneity of executable files and often produces byte sequences that the feature extraction function $\phi$ cannot parse into useful PE-representative features. We therefore replace the uniform deletion probability with an input-dependent deletion distribution that reflects PE-specific candidate locations for perturbation.

\subsubsection{Uniform Randomized Deletion}

Let $x=(x_1,x_2,\ldots,x_n)$ denote an executable consisting of $n$ bytes. Under uniform randomized deletion, each byte is independently deleted with a probability of $\delta\in[0,1]$. Specifically,

\begin{equation}
D_i \sim \mathrm{Bernoulli}(\delta), \quad
D_i =
\begin{cases}
1, & \text{byte } i \text{ deleted}, \\
0, & \text{otherwise}.
\end{cases}
\label{eq:uniform-deletion-indicator}
\end{equation}

The perturbed executable $\tilde{x}$ is obtained by deleting every
byte for which $D_i=1$. Uniform deletion treats all byte
positions identically, regardless of their structural role in the
executable. For PE files, however, deleting bytes from
different regions can have substantially different effects on
structural validity and functionality. This motivates an input-dependent deletion distribution.

\subsubsection{Non-uniform Randomized Deletion}

For an executable $x$, let $q_1(x), q_2(x),\ldots,q_n(x)$ denote the vector of deletion probabilities.
The deletion indicators are independently sampled according to

\begin{equation}
D_i\sim\mathrm{Bernoulli}\left(q_i(x)\right),
\end{equation}
where uniform randomized deletion is recovered as the special case in which $q_i(x)=\delta$ for every $i$. In our framework, the deletion probabilities are determined from a PE-structure-aware perturbation region $S(x)$. Locations belonging to $S(x)$ are assigned a higher deletion probability, denoted by $p_{\mathrm{del,pos}}$, whereas locations outside $S(x)$ are assigned a lower deletion probability, denoted by $p_{\mathrm{del,neg}}$. Thus,

\begin{equation}
q_i(x)=
\begin{cases}
p_{\mathrm{del,pos}}, & i\in S(x),\\[1mm]
p_{\mathrm{del,neg}}, & i\notin S(x),
\end{cases}
\label{eq:nonuniform-deletion}
\end{equation}
where $0\leq p_{\mathrm{del,neg}}<p_{\mathrm{del,pos}}\leq1$.
We denote the resulting input-dependent deletion distribution by $Q_x$, so that the perturbed executable satisfies $\tilde{x}\sim Q_x$.

For the general non-uniform settings considered in our experiments, $p_{\mathrm{del,neg}}$ can be small but non-zero. This serves two purposes. First, it preserves a non-zero probability of deleting bytes outside the PE-aware perturbation region, which can be relevant when structural information outside $S(x)$ changes as a consequence of perturbations inside $S(x)$. Second, it helps account for rare evasion strategies that target bytes outside $S(x)$ while preserving structural validity, executability, and functionality.

\subsection{Constructing the PE-aware Perturbation Set}
\label{sec:candidate}

The PE-aware perturbation set identifies byte positions that are plausible candidates for deletion. We build this set from PE regions that typically do not carry executable code or essential structural metadata: section slack space and the overlay.
Section slack is the portion of a section's raw-data allocation that is not occupied by the section's actual content. Deleting bytes from this region may preserve the section's logical content. For an input executable \(x\), we denote the corresponding byte positions by $S_{\mathrm{slack}}(x)$. The overlay consists of bytes appended after the raw data of the last PE section. It is not mapped into memory by the loader and is therefore also a plausible target for deletion. We denote the corresponding byte positions by $S_{\mathrm{overlay}}(x)$. Therefore, the PE-aware perturbation set is the union of these two regions:

\begin{equation}
S(x)
=
S_{\mathrm{slack}}(x)
\cup
S_{\mathrm{overlay}}(x).
\label{eq:candidate-set}
\end{equation}

The set $S(x)$ is then used to construct the input-dependent deletion distribution using Equation~\eqref{eq:nonuniform-deletion}: byte positions in $S(x)$ receive a higher deletion probability, while positions outside $S(x)$ receive a lower probability.

\subsection{Validation-aware Monte Carlo Estimation}
\label{sec:validation}

Membership in $S(x)$ does not by itself guarantee that deleting a byte preserves the structural validity of an executable. Deletion may shift subsequent byte positions and can break the consistency of structural information such as offsets and sizes. The set $S(x)$ is therefore used only to bias the deletion distribution toward plausible regions. Structural validity must be checked separately, and we do so by introducing a validation-aware estimation procedure that evaluates the smoothed classifier only on MC variants that pass the validation checks. Let $V:\mathcal{X}\rightarrow\{0,1\}$ be a validation function defined by

\begin{equation}
V(x)=
\begin{cases}
1,&x\text{ passes enabled validation checks},\\
0,&\text{otherwise}.
\end{cases}
\end{equation}

The validation function combines parser-level and PE structural consistency checks, as detailed in Appendix~\ref{app:validation-checks}. Throughout this subsection, a perturbation is referred to as valid if it passes these checks. Such checks provide a practical approximation of structural validity but do not establish executability or functionality preservation.

Given an input executable $x$, let $Z_1,\ldots,Z_N\sim Q_x$ be $N$ independent perturbed byte sequences derived from $x$. The collection of valid perturbed executables is

\begin{equation}
\mathcal{B}(x)
=
\left\{
Z_j:V(Z_j)=1
\right\},
\end{equation}
where $N_{\mathrm{valid}} = \sum_{j=1}^{N}V(Z_j)$
denotes the number of variants accepted by the validation component,
and $N_{\mathrm{invalid}} = N-N_{\mathrm{valid}}$ denotes the
number of rejected variants.

Our framework supports both hard and soft voting for aggregating predictions over valid perturbations.
For a class $y\in\mathcal{Y}$, the validation-aware empirical class score is estimated as

\begin{equation}
\widehat{p}^{\,\mathrm{val}}_y(x)
=
\frac{1}{N_{\mathrm{valid}}}
\sum_{j:V(Z_j)=1}
\sigma_y(Z_j),
\label{eq:validation-aware-probability}
\end{equation}
where $\sigma_y(Z_j)$ denotes the class score assigned to $Z_j$, and the estimate is defined when $N_{\mathrm{valid}}>0$. Valid perturbations are passed through the feature extractor and classifier only after validation.

Given a decision threshold $\theta\in(0,1)$, the resulting validation-aware smoothed prediction is

\begin{equation}
g_{\mathrm{val}}(x)
=
\begin{cases}
1,
& N_{\mathrm{valid}}>0 \land \widehat{p}^{\,\mathrm{val}}_1(x)\geq\theta,\\[2mm]
0,
& N_{\mathrm{valid}}>0 \land \widehat{p}^{\,\mathrm{val}}_1(x)<\theta,\\[2mm]
\bot,
& N_{\mathrm{valid}}=0,
\end{cases}
\label{eq:validation-aware-classifier}
\end{equation}
where $\bot$ denotes abstention. Abstention occurs when none of the sampled perturbations is valid; in this case, the procedure does not estimate the class scores and therefore does not make a prediction.

For hard voting, $\sigma(z)=F(z)\in\{0,1\}$, and $\theta=1/2$ recovers majority voting (with ties assigned to the malware class). For soft voting, the decision threshold $\theta$ is calibrated on a validation set. We additionally record the validity ratio

\begin{equation}
\gamma_v(x)
=
\frac{N_{\mathrm{valid}}}{N},
\label{eq:validity-ratio}
\end{equation}
which measures the fraction of sampled perturbations that pass the validation checks. Algorithm~\ref{alg:validation} in Appendix~\ref{app:algorithm1} summarizes the procedure for computing $g_{\mathrm{val}}(x)$ and $\gamma_v(x)$.

The validation step serves two practical purposes. First, it avoids passing files that fail the structural validation checks to the feature extraction pipeline. Second, it restricts the empirical smoothing procedure to the subset of the perturbation space that satisfies the specified validation criteria, rather than treating invalid files as ordinary classifier inputs. Although formal certification is possible in this setting, the resulting certified radii are generally too small to provide meaningful robustness guarantees, as discussed in~\S\ref{subsec:restricted_non_uniform}.

\subsection{Restricted Non-uniform Randomized Deletion}
\label{subsec:restricted_non_uniform}

For the formal certification proof, we consider a more restricted setting than the proposed general non-uniform deletion smoothing mechanism. In the general setting, bytes inside $S(x)$ are assigned a high deletion probability $p_{\mathrm{del,pos}}$, while bytes outside $S(x)$ are assigned a small deletion probability $p_{\mathrm{del,neg}}\geq 0$. As a result, the LCS-based bound underlying the certification proof contains a $p_{\mathrm{del,neg}}$ factor for unmatched bytes outside $S(x)$, which can substantially weaken the direct influence of $p_{\mathrm{del,pos}}$ on the resulting robustness bound. Consequently, even when $p_{\mathrm{del,pos}}$ is close to one, a small $p_{\mathrm{del,neg}}$ can lead to zero or near-zero certified radii. To avoid this issue, we restrict the deletion space to a subset of $S(x)$. Let

\begin{equation}
S_{\mathrm{restrict}}(x)
=
S_{\mathrm{slack,last}}(x)
\cup
S_{\mathrm{overlay}}(x),
\end{equation}
where $S_{\mathrm{slack,last}}(x)\subseteq S_{\mathrm{slack}}(x)$ denotes the slack space of the last PE section, followed by $S_{\mathrm{overlay}}(x)$, which denotes the overlay. The corresponding deletion probability is

\begin{equation}
q_i(x)=
\begin{cases}
p_{\mathrm{del,pos}},
& i\in S_{\mathrm{restrict}}(x),\\[1mm]
0,
& i\notin S_{\mathrm{restrict}}(x).
\end{cases}
\label{eq:restricted-deletion}
\end{equation}

This restriction confines deletion to a contiguous trailing region consisting of section slack and the overlay, leaving the contents and positions of all preceding bytes unchanged. This makes the region a natural candidate for transformations designed to preserve structural validity, executability, and functionality. These regions have been widely used in problem-space evasion attacks to introduce realizable perturbations~\cite{kolosnjaji2018adversarial,kreuk2018deceiving,
suciu2019exploring,song2022mab}. Because establishing semantic equivalence between arbitrary programs is generally undecidable~\cite{barr2015automated}, such approaches rely on problem-space transformations designed to preserve functionality under specific assumptions. Following this principle, we assume that, for the executables under consideration, deleting any subset of bytes within \(S_{\mathrm{restrict}}(x)\) preserves structural validity, executability, and functionality, eliminating the need for additional validation under this assumption. We discuss the limitations of this assumption and empirically assess executability preservation in Appendix~\ref{app:executability-preservation}. Restricting both randomized deletion and admissible adversarial modifications to this region eliminates the \(p_{\mathrm{del,neg}}\) factor from the LCS-based bound, leaving \(p_{\mathrm{del,pos}}\) as the only deletion probability involved in certification.

\subsection{Proposed Robustness Certification Proof}
\label{subsec:fromal_proof_restricted}

To obtain a meaningful robustness certification radius, we now turn to the
certification statement in Equation~\eqref{eq:realizable-certification}: the
prediction of the smoothed classifier must not change for any realizable
adversarial input. As in RS-Del~\cite{huang2023rsdel},
we do not rely on the internals of the base detector $F=h\circ\phi$: the feature extractor
$\phi$ and the classifier $h$ form a black box. However, RS-Del only uses the predicted class
by this black box, while we use the score it returns for each file
(\S\ref{subsec:pe-certified-robustness}).

We call $S_{\mathrm{restrict}}(x)$ the \emph{editable region} of $x$ and
$P(x)=\{1,\ldots,|x|\}\setminus S_{\mathrm{restrict}}(x)$ its
\emph{protected part}, which is never deleted.

\subsubsection{From Uniform to Input-dependent Deletion}

RS-Del pairs the deletion outcomes of $x$ and $x'$ through a longest common
subsequence $z^\star$ of the two inputs: every outcome of $x'$ that
retains only bytes of $z^\star$ is paired with the outcome of $x$ that retains
the same bytes, so that both feed the same sequence to the base detector. With a uniform deletion probability, the
factors of the common bytes cancel out, and the ratio of the two probabilities
is simply $p_{\mathrm{del}}^{|x'|-|x|}$. With our input-dependent
probabilities $q_i(x)$, the same cancelation requires two conditions:
\begin{itemize}
\item[(C1)] every byte edited by the adversary, i.e., left out of the common
subsequence, has a positive deletion probability and hence lies in the
editable region of its file;
\item[(C2)] every common byte is deleted with the same probability in $x$ and
$x'$, i.e., it lies in $S_{\mathrm{restrict}}(x)$ if and only if its counterpart
lies in $S_{\mathrm{restrict}}(x')$.
\end{itemize}
Neither condition follows from $d_{\mathrm{Lev}}(x,x')\le r$ or from
realizability alone. For instance, an ordinary LCS matches bytes by value only
and may pair a byte of the editable region with an equal protected byte. We
therefore build both conditions into the threat model through the notion of
\emph{safe edits}.

\subsubsection{Safe Edits}

We start from the problem-space notion of safety.

\begin{definition}[Safe PE Problem-Space Transformations]
\label{def:safe-transformation}
Let $x$ be a valid and executable Windows PE file. A problem-space
transformation $T$ producing $x'=T(x)$ is a \emph{safe PE problem-space
transformation} if $\Psi(x')=1$, i.e., $x'$ is structurally valid, executable, and
$\operatorname{Sem}(x')=\operatorname{Sem}(x)$.
\end{definition}

This definition constrains only the resulting file, so we refine it at the
level of the three elementary edit operations of RS-Del. Since the overlay
begins where the raw data of the last section ends, the editable region is a
suffix of the file,
\begin{equation}
S_{\mathrm{restrict}}(x)=\{t(x),t(x)+1,\ldots,|x|\},
\label{eq:editable-suffix}
\end{equation}
where $t(x)$ is the first byte of the slack of the last section, or of the overlay
if there is no slack ($t(x)=|x|+1$ if the region is empty). The offset $t(x)$
is determined by the section table, which lies in $P(x)$.

\begin{definition}[Safe edits]
\label{def:safe-edits}
A \emph{safe deletion} removes a byte $x_i$ with $i\in S_{\mathrm{restrict}}(x)$;
a \emph{safe substitution} replaces a byte $x_i$ with
$i\in S_{\mathrm{restrict}}(x)$ by a different value; and a \emph{safe insertion}
inserts a new byte before position $i$, for some $t(x)\le i\le|x|+1$. In
addition, the edit must be a safe PE problem-space transformation of $x$.
\end{definition}

For the executables we certify, we assume that the positional condition
implies the second one, i.e., that the structural validity, executability, and
functionality of $x$ depend neither on the content nor on the length of its
editable region, as motivated in \S\ref{subsec:restricted_non_uniform}. This excludes,
for example, files that read their own overlay, such as self-extracting
installers.

\begin{lemma}[Properties of safe edits]
\label{lem:safe-edits}
Let $x'$ be obtained from $x$ by a safe edit. Then:
\begin{itemize}
\item[(i)] $x'_i=x_i$ for every $i<t(x)$, and $t(x')=t(x)$;
\item[(ii)] every byte of $x$ that is neither deleted nor substituted lies in
$S_{\mathrm{restrict}}(x')$ if and only if it lies in $S_{\mathrm{restrict}}(x)$, and every
inserted or substituted byte lies in $S_{\mathrm{restrict}}(x')$;
\item[(iii)] any finite sequence of safe edits applied to $x$ is a safe PE
problem-space transformation of $x$.
\end{itemize}
\end{lemma}

Intuitively, a safe edit acts only on the editable suffix, so the section
table and every protected byte keep their values and offsets, and the
editable suffix starts at the same offset in $x'$. The proof is given in
Appendix~\ref{app:proof-safe-edits}.

Applied edit by edit, the lemma shows that any sequence of safe edits
satisfies (C1) and (C2) and yields a realizable file. It also applies to the
smoothing samples: $Q_x$ deletes only bytes of $S_{\mathrm{restrict}}(x)$, so each
sample results from a sequence of safe deletions, which is why no validation
is needed in the certification setting.

\subsubsection{Certified Neighborhood}

As RS-Del defines the edit distance with respect to a set of elementary
operations, we let $d_{\mathrm{safe}}(x,x')$ be the minimum number of safe
edits that transform $x$ into $x'$ ($\infty$ if there is none), and
\begin{equation}
\mathcal{A}^{\mathrm{safe}}_r(x)
=
\left\{
x' : d_{\mathrm{safe}}(x,x')\le r
\right\}.
\label{eq:safe-neighborhood}
\end{equation}
Since $d_{\mathrm{Lev}}(x,x')\le d_{\mathrm{safe}}(x,x')$ and, by
Lemma~\ref{lem:safe-edits}(iii), $\Psi(x')=1$, we have
$\mathcal{A}^{\mathrm{safe}}_r(x)\subseteq\mathcal{A}_r(x)$: the certificate
covers realizable inputs only, with the radius still counted in byte edits as
in RS-Del.

In \S\ref{subsec:pe-certified-robustness}, sequences of safe edits are
represented by the alignments they induce between $x$ and $x'$. By
Lemma~\ref{lem:safe-edits}, these alignments are admissible.

\subsection{Certified Robustness under Metadata-Preserving Edits}
\label{subsec:pe-certified-robustness}

We follow the three steps of RS-Del~\cite{huang2023rsdel}, adapting them for our restricted deletion setting and soft voting: we pair deletion
outcomes that produce the same subsequence, lower bound $p_y$ at a fixed
adversarial input, and minimize this bound over
$\mathcal{A}^{\mathrm{safe}}_r(x)$. In RS-Del, $p_y$ is the probability that
the base classifier predicts $y$ on a deletion outcome, so that each outcome
contributes a hard vote. Under soft voting,
$p_y$ is the expected score of the base detector over the deletion
outcomes, defined in Equation~\eqref{eq:pe-smoothed-score}
below. Throughout, $Q_x$ is the restricted
distribution of Equation~\eqref{eq:restricted-deletion}, i.e., the
non-uniform distribution with $p_{\mathrm{del,pos}}\in(0,1)$ on
$S_{\mathrm{restrict}}(x)$ and $p_{\mathrm{del,neg}}=0$ outside it. We give
the main idea of each proof below; the full proofs are deferred to
Appendix~\ref{app:certification-proofs}.
Our certification covers both hard and soft voting. We present the proof
using the more general bounded-score formulation, which includes hard voting
by setting $\sigma_y(z)=\mathbf{1}\{F(z)=y\}$.
The hard-voting specialization and its certified radius are given in
Appendix~\ref{app:hard-voting}.

\subsubsection{Score-based Smoothed Detector}
For the deletion distribution $Q_x$, the smoothed score of class $y$
and the smoothed detector are
\begin{equation}
\mu_y=p_y(x)=\mathbb{E}_{Z\sim Q_x}\left[\sigma_y(Z)\right],
\label{eq:pe-smoothed-score}
\end{equation}
\begin{equation}
f(x)=\mathbf{1}\{p_1(x)\ge\theta\}.
\label{eq:pe-smoothed-detector}
\end{equation}
Since $p_0(x)=1-p_1(x)$, letting $\nu_1=\theta$ and $\nu_0=1-\theta$,
$p_y(x')>\nu_y$ implies $f(x')=y$, so it suffices to lower bound $p_y(x')$.
The certificate requires the scores to be bounded; otherwise a deletion
outcome of arbitrarily small probability could carry an arbitrarily large
score and move $p_y$ arbitrarily far. A score in a known range $[m,M]$ can be
rescaled to $[0,1]$.

\subsubsection{Admissible Edit Model}

Let $x'$ be obtained from $x$ through a sequence of safe edits. The sequence
induces an alignment of $x$ and $x'$ with $n_{\mathrm{ins}}$ insertion, $n_{\mathrm{del}}$ deletion, and $n_{\mathrm{sub}}$
substitution columns, where $n_{\mathrm{ins}}+n_{\mathrm{del}}+n_{\mathrm{sub}}$ is at most the number of edits, and all
other bytes are matched unchanged. By Lemma~\ref{lem:safe-edits}, this
alignment is \emph{admissible}: every unmatched byte lies in the editable
region of its file, every protected byte is matched unchanged, and every
matched pair $i\leftrightarrow j$ satisfies
\begin{equation}
i\in S_{\mathrm{restrict}}(x)
\quad\Longleftrightarrow\quad
j\in S_{\mathrm{restrict}}(x').
\label{eq:pe-membership-preservation}
\end{equation}
Let $z$ be the sequence of matched bytes, with index sets $\epsilon^\star$ in
$x$ and $\epsilon'^\star$ in $x'$. The numbers of unmatched bytes are
\begin{equation}
\begin{split}
a &= |x|-|z| = n_{\mathrm{del}}+n_{\mathrm{sub}}, \\
b &= |x'|-|z| = n_{\mathrm{ins}}+n_{\mathrm{sub}}.
\end{split}
\label{eq:pe-unmatched-counts}
\end{equation}
Unlike RS-Del, we pair outcomes through $z$ rather than through an arbitrary
LCS, which guarantees equal byte values but not
Equation~\eqref{eq:pe-membership-preservation}; maximality of $z$ is not
needed.

\subsubsection{Matched Deletion Outcomes}

For a retained-index set $\epsilon\subseteq\{1,\ldots,|x|\}$, let
$G(x,\epsilon)$ be the corresponding subsequence of $x$, and let
\begin{equation}
s(\epsilon,x)
=\prod_{i\in\epsilon}(1-q_i(x))\prod_{i\notin\epsilon}q_i(x)
\end{equation}
be the probability of retaining exactly $\epsilon$ under $Q_x$, which is zero whenever $\epsilon$ misses a
protected byte. The smoothed score of
Equation~\eqref{eq:pe-smoothed-score} is then the finite sum
\begin{equation}
p_y(x)=\sum_{\epsilon:s(\epsilon,x)>0}s(\epsilon,x)\,\sigma_y(G(x,\epsilon)).
\label{eq:pe-smoothed-score-sum}
\end{equation}
By Lemma~\ref{lem:safe-edits}, every outcome with positive probability is a
valid file, so the base detector is only evaluated on valid inputs.

\begin{lemma}[Equivalent deletion outcomes]
\label{lem:pe-equivalent-outcomes}
There is a bijection $m:2^{\epsilon^\star}\to2^{\epsilon'^\star}$ such that,
for every $\epsilon\subseteq\epsilon^\star$,
$G(x,\epsilon)=G(x',m(\epsilon))$ and
$s(m(\epsilon),x')=p_{\mathrm{del,pos}}^{b-a}s(\epsilon,x)$.
\end{lemma}

This is the counterpart of the probability ratio of RS-Del
(Equation~\eqref{eq:rsdel_probability_ratio}). Matched bytes have equal values
and, by Equation~\eqref{eq:pe-membership-preservation}, equal deletion
probabilities, giving identical factors in the two products; the remaining factors
come from the $a$ and $b$ unmatched bytes, which lie in the editable regions
and are each deleted with probability $p_{\mathrm{del,pos}}$ (proof in
Appendix~\ref{app:proof-equivalent-outcomes}). The lemma does not involve the
base detector. Paired outcomes of positive probability yield the same valid
file and hence the same score: $\sigma_y(G(x,\epsilon))=\sigma_y(G(x',m(\epsilon)))$.

\subsubsection{Score Bound for a Fixed Adversarial Input}

\begin{theorem}[Fixed-input score bound]
\label{thm:pe-fixed-input}
For every $x'$ obtained from $x$ through safe edits, with the induced
alignment as above,
\begin{equation}
\begin{aligned}
p_y(x')
&\ge\max\{0,\ p_{\mathrm{del,pos}}^{b-a}(\mu_y-1+p_{\mathrm{del,pos}}^a)\}\\
&=\max\{0,\ p_{\mathrm{del,pos}}^{n_{\mathrm{ins}}-n_{\mathrm{del}}}(\mu_y-1+p_{\mathrm{del,pos}}^{n_{\mathrm{del}}+n_{\mathrm{sub}}})\}.
\end{aligned}
\label{eq:pe-fixed-input-bound}
\end{equation}
\end{theorem}

Following RS-Del, we consider the outcomes of $x'$ that retain only
matched bytes. Their contribution is a lower bound on $p_y(x')$ because
the scores are nonnegative. By Lemma~\ref{lem:pe-equivalent-outcomes},
this contribution equals $p_{\mathrm{del,pos}}^{b-a}$ times that of the
corresponding outcomes of $x$. These outcomes delete all $a$ unmatched
bytes. Under the restricted setting of \S\ref{subsec:restricted_non_uniform},
each of these bytes lies in $S_{\mathrm{restrict}}(x)$, so their joint
deletion probability is $p_{\mathrm{del,pos}}^a$, with no
$p_{\mathrm{del,neg}}$ factor. The other outcomes of $x$ have total
probability $1-p_{\mathrm{del,pos}}^a$ and contribute at most this amount
to $\mu_y$, since $\sigma_y\le1$. The outcomes retaining only matched
bytes therefore contribute at least $\mu_y-1+p_{\mathrm{del,pos}}^a$.
Combining this with the probability ratio gives the stated bound; the
full proof is provided in Appendix~\ref{app:proof-fixed-input}.

As in RS-Del, the bound depends on the base detector only through
$\mu_y$. In the soft-voting setting, $\mu_y$ is the expected class score,
so any detector with scores in $[0,1]$ and the same value of $\mu_y$ at
$x$ satisfies the same bound.

\subsubsection{Minimization over the Neighborhood}

\begin{theorem}[Restricted edit-radius bound]
\label{thm:pe-radius-bound}
For every $x'\in\mathcal{A}^{\mathrm{safe}}_r(x)$,
\begin{equation}
p_y(x')\ge\max\{0,\ \mu_y-1+p_{\mathrm{del,pos}}^r\}.
\label{eq:pe-radius-confidence}
\end{equation}
\end{theorem}

This is the Levenshtein bound of RS-Del in
Equation~\eqref{eq:rsdel-uniform-bound}, with $p_{\mathrm{del}}$ replaced by
$p_{\mathrm{del,pos}}$, the class probability replaced by the smoothed score,
and the neighborhood restricted to safe edits.
Since the alignment induced by
at most $r$ safe edits satisfies $a,b\le r$, a case analysis
based on the sign of $b-a$, using only the fact that
$\mu_y\le1$, establishes that the lower bound in
Theorem~\ref{thm:pe-fixed-input} is at least
$\mu_y-1+p_{\mathrm{del,pos}}^r$ (see
Appendix~\ref{app:proof-radius-bound} for the proof).
Combined with the decision rule of
Equation~\eqref{eq:pe-smoothed-detector}, this bound yields
the robustness certificate.

\begin{corollary}[Certified prediction]
\label{cor:pe-certified-prediction}
Let $y\in\mathcal{Y}$ and $r\in\mathbb{N}_0$. If
$\mu_y-1+p_{\mathrm{del,pos}}^r>\nu_y$, then $f(x')=y$ for every
$x'\in\mathcal{A}^{\mathrm{safe}}_r(x)$.
\end{corollary}

\begin{proof}
By Theorem~\ref{thm:pe-radius-bound}, $p_y(x')>\nu_y$ for every
$x'\in\mathcal{A}^{\mathrm{safe}}_r(x)$. For $y=1$, this gives
$p_1(x')>\theta$; for $y=0$, it gives $p_1(x')=1-p_0(x')<\theta$. In both
cases, $f(x')=y$ by Equation~\eqref{eq:pe-smoothed-detector}.
\end{proof}

\subsubsection{Monte Carlo Estimation and Certified Radius}



Under the safety assumption of \S\ref{subsec:restricted_non_uniform}, the
restricted deletions preserve structural validity, executability, and
functionality (Lemma~\ref{lem:safe-edits}). We therefore use all variants drawn
from $Q_x$ to estimate the smoothed scores, without applying the validation
function. The certificate below concerns the smoothed detector $f$ defined in
Equation~\eqref{eq:pe-smoothed-detector}.

As in RS-Del, we select the candidate class on separate samples: we draw
$N_0$ samples from $Q_x$ and set $y=1$ if their average malware score is at
least $\theta$, and $y=0$ otherwise. We then draw $Z_1,\ldots,Z_N\sim Q_x$ and
compute, from the class scores $\sigma_y(Z_1),\ldots,\sigma_y(Z_N)$, a
one-sided lower confidence bound $\underline\mu_y$ on $\mu_y$, i.e.,
$\Pr[\underline\mu_y\le\mu_y]\ge1-\alpha$. Since these scores are independent
and bounded in $[0,1]$, any confidence bound for the mean of a bounded random
variable can be used, for instance the empirical Bernstein bound~\cite{MaurerP09}, which MACER~\cite{ZhaiDHZGRH020} also uses to certify its
soft smoothed classifier:
\begin{equation}
\begin{aligned}
\widehat\mu_y&=\frac{1}{N}\sum_{j=1}^{N}\sigma_y(Z_j),\\
\widehat v_y&=\frac{1}{N-1}\sum_{j=1}^{N}
  \bigl(\sigma_y(Z_j)-\widehat\mu_y\bigr)^2,\\
\varepsilon_y&=\sqrt{\frac{2\widehat v_y\ln(2/\alpha)}{N}}
  +\frac{7\ln(2/\alpha)}{3(N-1)},\\
\underline\mu_y&=\max\{0,\widehat\mu_y-\varepsilon_y\}.
\end{aligned}
\label{eq:pe-score-lcb}
\end{equation} Here $N\ge2$ counts only the independent certification samples, and
$\widehat v_y$ is their unbiased sample variance.

For hard voting, the scores are Bernoulli indicators, and a binomial lower
confidence bound is used instead. The corresponding certification procedure
and radius are given in Appendix~\ref{app:hard-voting}.

On the event $\underline\mu_y\le\mu_y$, which has probability at least
$1-\alpha$, the condition of Corollary~\ref{cor:pe-certified-prediction}
holds whenever it holds with $\underline\mu_y$ in place of $\mu_y$, for all
radii simultaneously. Hence $f(x')=y$ for every
$x'\in\mathcal{A}^{\mathrm{safe}}_{r^\star}(x)$, where
\begin{equation}
r^\star=
\left\lceil\frac{\log(1+\nu_y-\underline\mu_y)}{\log p_{\mathrm{del,pos}}}\right\rceil-1
\label{eq:pe-certified-radius}
\end{equation}
is the largest integer satisfying
$\underline\mu_y-1+p_{\mathrm{del,pos}}^{r}>\nu_y$. 
If
$\underline\mu_y\le\nu_y$, the procedure abstains.


\subsection{Relating Problem-Space and Feature-Space Certificates}
\label{subsec:ps-fs}

Our certificate is stated in the problem space, with a radius counted in safe byte edits, whereas robustness guarantees for feature-engineered detectors are usually expressed as balls in the feature space $\mathbb{R}^d$. The certified neighborhood $\mathcal{A}^{\mathrm{safe}}_r(x)$ of Equation~\eqref{eq:safe-neighborhood} maps to the reachable feature set

\begin{equation*}
\mathcal{R}_{\phi}(x,r)
=
\left\{
\phi(x')
:
x'\in\mathcal{A}^{\mathrm{safe}}_r(x)
\right\},
\end{equation*}
which contains the feature vectors of all structurally valid,
executable, and functionality-preserving PE files (Lemma~\ref{lem:safe-edits}(iii)) that an adversary can produce with at most $r$ safe edits. These are the vectors that matter for realizable attacks, but they do not form a ball in $\mathbb{R}^d$. Below, we explain why a feature-space certified radius cannot be derived from $r$.

\noindent{\textbf{Why a feature-space certified radius does not follow.}}
A certified radius $\varepsilon$ in feature space would guarantee the prediction $y$ for every $v$ with $d_{\mathrm{FS}}(v,\phi(x))\le\varepsilon$, for some distance $d_{\mathrm{FS}}$ on $\mathbb{R}^d$. Our certificate cannot provide this guarantee for two main reasons.

First, the smoothed classifier $f$ is not a function of the feature vector. Although $F=h\circ\phi$ works on features, the deletions are applied to the bytes before $\phi$, so $Q_{x'}$ depends on the whole file $x'$ and not only on $\phi(x')$. Two files with the same features may therefore receive different smoothed predictions, and a feature-space statement about $f$ can only refer to the files that produce a given set of feature vectors.

Second, the certified files do not fill a ball in feature space. Since $\mathcal{A}^{\mathrm{safe}}_r(x)$ is finite, $\mathcal{R}_{\phi}(x,r)$ is a finite set of points. The natural candidate radius is the largest feature-space distance reached by a certified file,

\begin{equation*}
\Delta_r(x)
=
\max_{x'\in\mathcal{A}^{\mathrm{safe}}_r(x)}
d_{\mathrm{FS}}
\left(
\phi(x'),
\phi(x)
\right),
\end{equation*}

so that every certified file lies in the ball of radius $\Delta_r(x)$ around $\phi(x)$. The converse, however, is false. Features summarize a file through aggregate statistics, so feature distance does not grow with edit distance: a few edits can move the features far, while many edits can barely change them (reordering bytes, for instance, leaves a byte histogram unchanged). A file that needs more than $r$ safe edits and is therefore not certified may thus be closer to $\phi(x)$ than $\Delta_r(x)$, and even closer than some certified files. This holds even among the valid files obtained through safe edits, which are the ones relevant to our threat model. The ball also contains vectors that no executable realizes or that require editing the protected part. Then, no ball of positive radius around $\phi(x)$, including the one of radius $\Delta_r(x)$, is covered by the certificate.

A possible probabilistic bridge between problem-space and feature-space certificates is outlined in Appendix~\ref{app:ps-fs}, and we leave its further development to future work.

\section{Experiments}
\label{sec:experiments}

This section evaluates the proposed framework for feature-engineered Windows
malware detection. We first evaluate the two proposed components through a
$2\times2$ ablation study, considering two deletion strategies (uniform and
non-uniform) and two validation policies (with and without validation). We then
separately evaluate the restricted non-uniform deletion setting used for the
formal robustness certification.

\noindent\textbf{{Uniform Deletion Without Validation.}}
Each byte is deleted with the same probability, and generated
perturbations are processed without an explicit validation step.
This setting serves as the uniform-deletion baseline.
Under hard voting, this setting corresponds to the original
RS-Del method~\cite{huang2023rsdel}. We also extend RS-Del to soft voting and report
the results of both voting schemes.

\noindent\textbf{{Uniform Deletion with Validation.}}
The same uniform deletion distribution is used, but generated perturbations
are validated before feature extraction and classification. This setting
isolates the effect of validation while keeping the deletion strategy fixed.

\noindent\textbf{{Non-uniform Deletion without Validation.}}
The input-dependent deletion distribution based on Equation~\eqref{eq:nonuniform-deletion}
uses a higher deletion probability for locations in $S(x)$ and a
lower deletion probability elsewhere. No explicit validation step is applied
before classification. This setting isolates the effect of the non-uniform
deletion strategy.

\noindent\textbf{{Non-uniform Deletion with Validation}}
The input-dependent non-uniform deletion distribution is combined with the
validation procedure described in \S\ref{sec:validation}. Only structurally
valid generated perturbations contribute to the empirical estimation.

These four settings allow us to evaluate the effects of non-uniform deletion
and validation while keeping the remaining components of the framework fixed.
For these settings, we vary $p_{\mathrm{del,pos}}$, $p_{\mathrm{del,neg}}$, and the
number of variants generated for MC sampling, $N$, and evaluate the
resulting structural validity and classification performance.

In addition to the four ablation settings, we evaluate the
\textit{Restricted-Non-uniform Deletion without Validation} setting used for
the formal robustness certification in \S\ref{subsec:fromal_proof_restricted}.
In this setting, deletion is restricted to $S_{\mathrm{restrict}}(x)$, with
$p_{\mathrm{del,neg}}=0$, so that structural validity is preserved under the safety assumptions of the restricted setting and no validation step is required. We also vary $p_{\mathrm{del,pos}}$ to evaluate its effects on the resulting certified robustness.

In particular, the paper seeks to answer the following research questions:

\noindent\textbf{RQ1:}
Does non-uniform deletion with validation increase the fraction of variants that produce useful feature representations and the smoothed accuracy compared with uniform deletion?

\noindent\textbf{RQ2:} How sensitive are the observed benefits to changes in
the smoothing parameters, including the number of samples $N$ and the
deletion probabilities $p_{\mathrm{del,pos}}$ and
$p_{\mathrm{del,neg}}$?

\noindent\textbf{RQ3:} Can non-uniform deletion provide meaningful certified
robustness for feature-engineered malware detectors?

\noindent\textbf{RQ4:} Do the robustness benefits of the proposed framework
translate to improved robustness against empirical adversarial evasion
attacks?


\subsection{Experimental Setup}
\label{sec:setup}

We evaluate on 100{,}000 PE files (50{,}000 malware, 50{,}000 benign) spanning
2009--2026, partitioned $80/10/10$ into training, validation, and test sets.
For evaluation, we randomly select 500 test samples to balance coverage against
the computational cost of generating and validating perturbed variants. Each
executable is represented by the 2{,}568-dimensional feature-engineering
pipeline of~\cite{joyce2025ember2024}, and we train three classifiers with different architectures and capacities:
a DNN, SVM, and SDT. All three classifiers are
calibrated to a $1\%$ false-positive rate on the validation set. For smoothed classification with soft voting, we apply each
smoothing configuration to 500 validation samples and select the
decision threshold corresponding to the ROC operating point closest
to $(\mathrm{FPR}=0,\mathrm{TPR}=1)$. The selected threshold is then
applied to the test set under the same smoothing configuration. All experiments run on a dedicated instance with an NVIDIA RTX 4080 SUPER
GPU, a 20-core Intel i7-14700K CPU, and 94~GB of RAM. Full dataset, training, and model details, along with the
soft-voting threshold-selection procedure, are provided in
Appendix~\ref{sec:setup_appendix}.

\subsection{Results}
\label{subsec:results}

To address the RQs introduced in \S\ref{sec:experiments},
we conduct a systematic evaluation of the proposed framework
across different smoothing designs, parameter settings,
and robustness scenarios.
As reported in Tables~\ref{tab:dnn_ablation}--\ref{tab:sdt_ablation}
in Appendix~\ref{sec:smoothing_design_ablation}, applying
randomized smoothing to just $500$ files requires approximately
$6$--$22$ hours of cumulative execution time, depending on
the smoothing configuration.
This computational cost makes applying smoothing to the
much larger training set impractical.
We therefore apply randomized smoothing exclusively at
inference time, without retraining the underlying classifiers.

\subsubsection{RQ1 \& RQ2: Smoothing Design and Parameter Sensitivity}
\label{subsubsec:rq1-rq2}
\begin{figure}[t]
    \centering
    \includegraphics[width=\columnwidth]
        {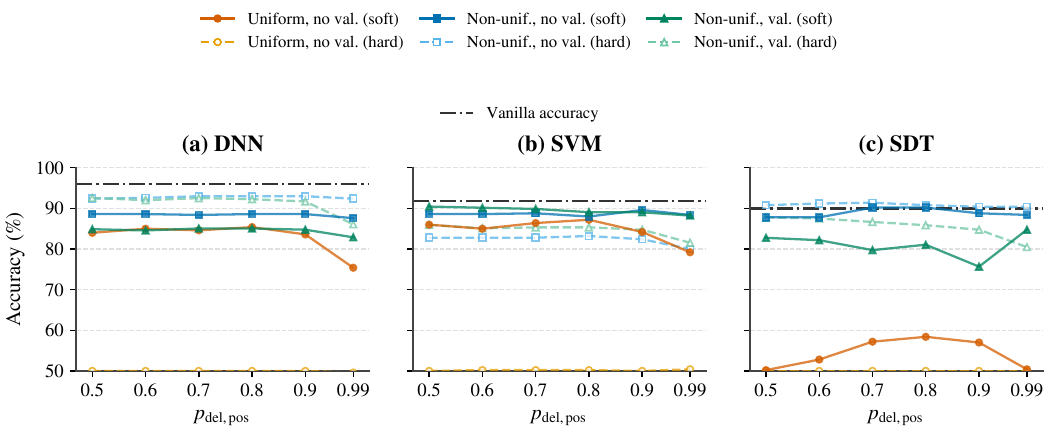}
    \caption{Impact of deletion strategy, validation policy,
and voting strategy (soft vs. hard) on the classification
accuracy of (a) DNN, (b) SVM, and (c) SDT, with $N=500$
and $p_{\mathrm{del,neg}}=0.001$ for non-uniform deletion.
Horizontal dash-dotted lines indicate the accuracy of the
corresponding vanilla classifiers over the entire evaluation
set. Uniform deletion with validation is omitted because
no generated variants pass validation. Uniform deletion without validation under hard voting
corresponds to the RS-Del baseline.}
    \label{fig:smoothing_ablation_accuracy}
\end{figure}
\begin{figure}[t]
    \centering
    \includegraphics[width=\columnwidth]
        {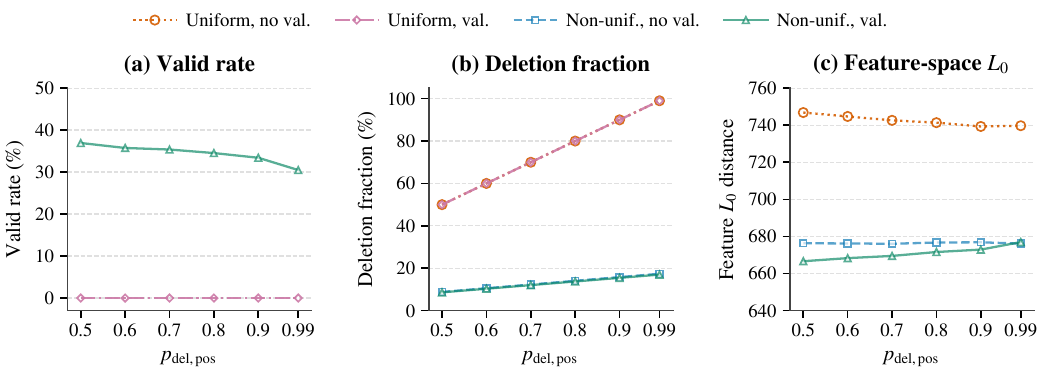}
    \caption{Impact of deletion strategy and validation policy
on (a) valid variant rate, (b) byte-level deletion fraction, and
(c) feature-space $L_0$ distance, with $N=500$ and
$p_{\mathrm{del,neg}}=0.001$.
The curves for uniform deletion with and without validation
coincide in (b). Results are identical for soft and hard voting. Uniform deletion without validation under hard voting
corresponds to the RS-Del baseline.}
    \label{fig:smoothing_ablation_perturbations}
\end{figure}
\begin{figure}[b]
    \centering
    \includegraphics[width=\columnwidth]
        {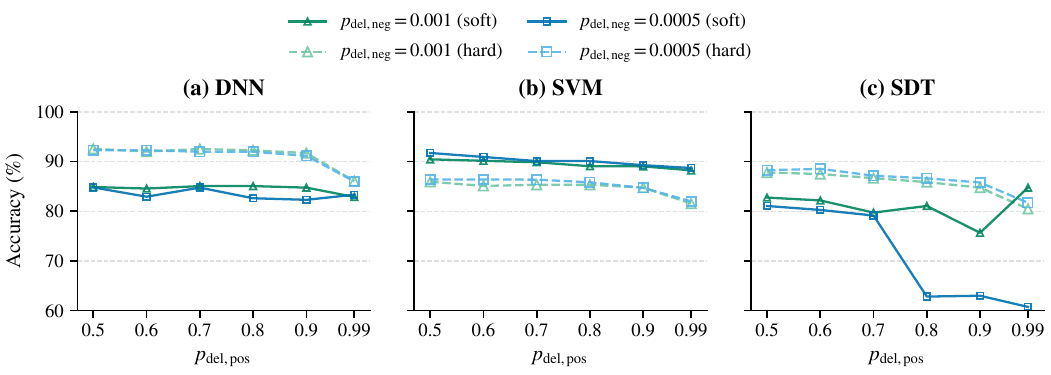}
    \caption{Sensitivity of classification accuracy to the
deletion probability outside the candidate region
($p_{\mathrm{del,neg}}$) under non-uniform deletion with
validation for (a) DNN, (b) SVM, and (c) SDT, using both
soft and hard voting with $N=500$.}
    \label{fig:smoothing_parameter_sensitivity}
\end{figure}

To investigate smoothing design and parameter sensitivity, we evaluate all four combinations of deletion strategy and
validation policy under soft and hard voting, with $N=500$
and $p_{\mathrm{del,pos}}\in\{0.5,0.6,0.7,0.8,0.9,0.99\}$,
fixing $p_{\mathrm{del,neg}}=0.001$ for the non-uniform
deletion settings.
We further examine sensitivity to $p_{\mathrm{del,neg}}$
and $N$. Complete ablation results, including execution times,
are provided in Appendix~\ref{sec:smoothing_design_ablation}.

\noindent\textbf{Impact of deletion strategy.}
Figure~\ref{fig:smoothing_ablation_accuracy} shows that
uniform deletion without validation under hard voting
(RS-Del) yields accuracies close to random guessing ($50\%$).
Soft voting improves accuracy to up to $85.40\%$ and
$87.20\%$ for the DNN and SVM, respectively.
However, meaningful certified radii require very high
deletion probabilities~\cite{huang2023rsdel}, and at
$p_{\mathrm{del,pos}}=0.99$, the DNN's and SVM's accuracy under
 uniform deletion with soft voting drop to $75.40\%$ and $79.20\%$, respectively.
In contrast, non-uniform deletion without validation
achieves accuracies of up to $93.00\%$ and $91.40\%$
for the DNN and SDT under hard voting,
and $89.60\%$ for the SVM under soft voting.

As shown in Figure~\ref{fig:smoothing_ablation_perturbations},
non-uniform deletion without validation reduces both
the deletion fraction ($8.83\%$--$17.40\%$ vs. $50\%$--$99\%$)
and feature-space $L_0$ distance ($676$--$677$ vs. $739$--$747$)
compared with uniform deletion.
Moreover, uniform deletion with validation produces no
valid variants, whereas non-uniform deletion achieves
valid rates of $30.48\%$--$36.91\%$, highlighting the
importance of PE-specific candidate regions.

\noindent\textbf{Impact of validation and voting strategy.}
Validation does not consistently improve accuracy.
For instance, accounting for abstentions by comparing against
vanilla classifiers on the same samples, validation increases the
DNN's absolute accuracy loss at $p_{\mathrm{del,pos}}=0.90$ from
$3.00\%$ to $3.74\%$ (hard voting) and from $7.40\%$ to $10.69\%$
(soft voting) (Table~\ref{tab:dnn_ablation}), but reduces the SVM's
loss at $p_{\mathrm{del,pos}}=0.50$ from $9.00\%$ to $6.10\%$
(hard voting) and from $3.20\%$ to $1.59\%$ (soft voting)
(Table~\ref{tab:svm_ablation}).
Under non-uniform deletion, hard voting generally
outperforms soft voting for the DNN and SDT, whereas
soft voting consistently outperforms hard voting for
the SVM, both with and without validation
(Figure~\ref{fig:smoothing_ablation_accuracy}).
Thus, the effectiveness of voting depends on both
the model architecture and the smoothing configuration.

\noindent\textbf{Sensitivity to $p_{\mathrm{del,neg}}$.}
Reducing $p_{\mathrm{del,neg}}$ from $0.001$ to $0.0005$
increases the valid rate by an average of $12.52\%$
in absolute terms across the evaluated $p_{\mathrm{del,pos}}$
values, but has limited impact on hard-voting accuracy,
with maximum absolute differences of $0.56\%$,
$1.29\%$, and $1.24\%$ for the DNN, SVM,
and SDT, respectively.
Soft voting exhibits greater sensitivity in some settings,
notably for the SDT, whose accuracy decreases from
$84.76\%$ to $60.75\%$ at $p_{\mathrm{del,pos}}=0.99$
(Figure~\ref{fig:smoothing_parameter_sensitivity}).
Thus, generating more valid variants does not necessarily
improve accuracy.
Full results are reported in Table~\ref{tab:p_del_neg_sensitivity}
in Appendix~\ref{app:p_del_neg_sensitivity}.

\noindent\textbf{Sensitivity to $N$.}
Preliminary experiments with $N=1000$ show only minor
accuracy differences compared with $N=500$.
Given the additional computational cost, we omit the
detailed results for $N=1000$.

\noindent\textbf{Computational cost.}
Non-uniform deletion also reduces computational cost.
For instance, without validation, the cumulative DNN
execution time ranges from $10.16$ to $11.99$ hours
under non-uniform deletion, compared with
$11.51$--$21.47$ hours under uniform deletion
(Table~\ref{tab:dnn_ablation}).
Our empirical analysis attributes this difference to
the higher cost of feature extraction from structurally
invalid PE files generated by uniform deletion. Even with this reduction, smoothing remains computationally
expensive, reflecting the repeated sampling and evaluation required
by the approach~\cite{cohen2019certified,huang2023rsdel}.

\subsubsection{RQ3: Certified Robustness}
\label{subsubsec:rq3}

\begin{table}[t]
\centering
\caption{Performance under restricted non-uniform deletion
without validation, using soft and hard voting with $N=500$
and $p_{\mathrm{del,neg}}=0$, compared with deterministic
stripping at inference time.
Certified radii are computed using an additional
$N=500$ samples for confidence-bound estimation. 
The vanilla accuracies of DNN,
SVM, and SDT are $96.00\%$, $91.80\%$, and $90.00\%$,
respectively. }
\label{tab:restricted_soft}
\setlength{\tabcolsep}{3.5pt}
\resizebox{\columnwidth}{!}{%
\begin{tabular}{lccccccc}
\toprule
\multirow{2}{*}{Model} &
\multirow{2}{*}{$p_{\mathrm{del,pos}}$} &
\multicolumn{2}{c}{Acc. (\%)} &
\multirow{2}{*}{\shortstack{Del. frac.\\ (\%)}} &
\multirow{2}{*}{\shortstack{Feature\\ $L_0$}} &
\multicolumn{2}{c}{PS (cert.~r.)} \\
\cmidrule(lr){3-4}
\cmidrule(lr){7-8}
& & Soft & Hard & & & Soft & Hard \\
\midrule
\multirow{6}{*}{DNN}
& 0.90   & 96.20 & 96.20 & 14 & 434 & 3       & 6 \\
& 0.99   & 95.40 & 95.60 & 16 & 433 & 51      & 66 \\
& 0.995  & 95.20 & 95.20 & 16 & 432 & 108     & 132 \\
& 0.999  & 94.80 & 95.00 & 16 & 432 & 852     & 665 \\
& 0.9999 & 94.80 & 95.00 & 16 & 431 & 8{,}664 & 6{,}660 \\
\cmidrule(lr){2-8}
& Det. stripping
& \multicolumn{2}{c}{94.80}
& 16 & 431
& \multicolumn{2}{c}{$\infty$} \\
\midrule
\multirow{6}{*}{SVM}
& 0.90   & 94.00 & 91.40 & 14 & 434 & 1       & 6 \\
& 0.99   & 94.20 & 89.80 & 16 & 433 & 17      & 66 \\
& 0.995  & 94.40 & 88.20 & 16 & 432 & 32      & 132 \\
& 0.999  & 94.40 & 87.00 & 16 & 432 & 161.5   & 665 \\
& 0.9999 & 94.40 & 86.20 & 16 & 431 & 1{,}630 & 6{,}660 \\
\cmidrule(lr){2-8}
& Det. stripping
& \multicolumn{2}{c}{85.40}
& 16 & 431
& \multicolumn{2}{c}{$\infty$} \\
\midrule
\multirow{6}{*}{SDT}
& 0.90   & 90.00 & 90.00 & 14 & 434 & 10      & 6 \\
& 0.99   & 93.80 & 90.00 & 16 & 433 & 91      & 66 \\
& 0.995  & 93.40 & 90.00 & 16 & 432 & 184     & 132 \\
& 0.999  & 93.20 & 90.00 & 16 & 432 & 922     & 665 \\
& 0.9999 & 93.00 & 90.00 & 16 & 431 & 9{,}054 & 6{,}660 \\
\cmidrule(lr){2-8}
& Det. stripping
& \multicolumn{2}{c}{89.80}
& 16 & 431
& \multicolumn{2}{c}{$\infty$} \\
\bottomrule
\end{tabular}%
}
\end{table}

\begin{figure}[b]
    \centering
    \includegraphics[width=\columnwidth]
        {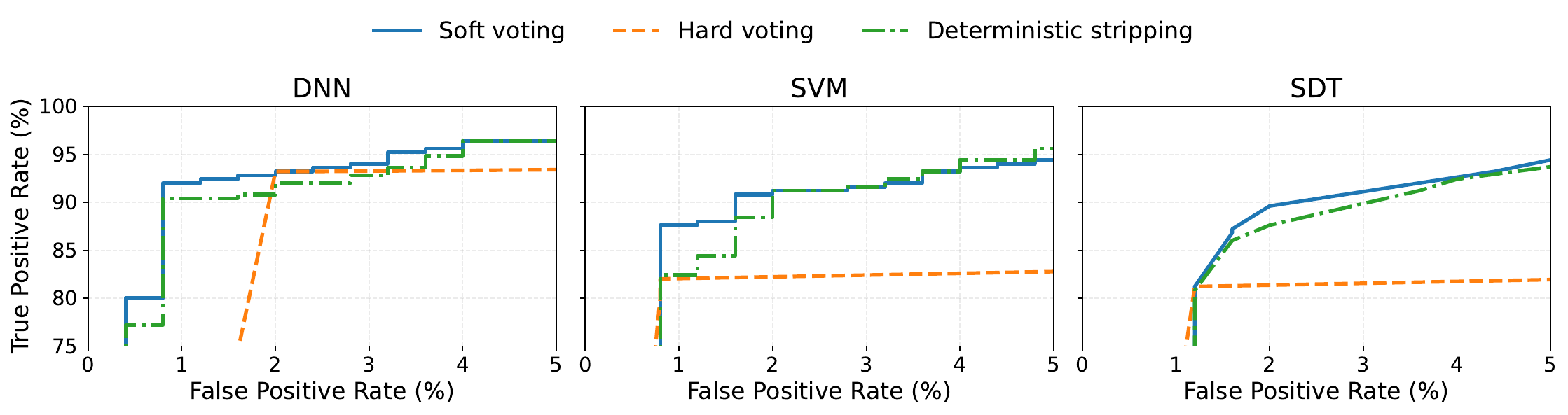}
    \caption{ROC curves for soft voting, hard voting,
    and deterministic stripping under the restricted threat
    model ($N=500$, $p_{\mathrm{del,pos}}=0.99$,
    $p_{\mathrm{del,neg}}=0$).}
    \label{fig:restricted_roc}
\end{figure}

We evaluate the proposed framework in the restricted setting
described in \S\ref{subsec:pe-certified-robustness}, where
deletion is confined to the slack space of the last PE section
and the overlay, with $p_{\mathrm{del,neg}}=0$.
Table~\ref{tab:restricted_soft} reports representative
results for all three classifiers with $N=500$ and
$p_{\mathrm{del,pos}}\geq0.90$. The complete results are
provided in Table~\ref{tab:restricted_full} of Appendix~\ref{app:restricted_results}.
The deletion fraction and feature $L_0$ are rounded to the
nearest integer and reported once for both voting strategies.

Restricting deletion to PE-specific mutable regions
substantially reduces feature-space perturbations, with a
mean feature $L_0$ of $431$--$435$, compared with
$660$--$677$ in the unrestricted non-uniform setting, reported in Tables~\ref{tab:dnn_ablation}, \ref{tab:svm_ablation}, and \ref{tab:sdt_ablation}.
Under the restricted setting, soft voting generally
outperforms hard voting in terms of classification accuracy.
At $p_{\mathrm{del,pos}}=0.9999$, soft voting improves
accuracy over hard voting by $8.20\%$ and $3.00\%$
in absolute terms for the SVM and SDT, respectively,
while maintaining comparable accuracy for the DNN.
Moreover, soft voting largely preserves the accuracy
of the vanilla DNN and improves upon that of the
vanilla SVM and SDT at high deletion probabilities.

\noindent\textbf{Comparison with deterministic stripping.}
As $p_{\mathrm{del,pos}}\to1$, our smoothing approach
converges to deterministic stripping, where all bytes
in the PE-specific mutable regions are removed.
This case provides an unbounded certified radius
under the restricted threat model.
However, randomized smoothing with soft voting outperforms
deterministic stripping in accuracy by up to $9.00\%$
and $4.00\%$ in absolute terms for the SVM and SDT,
respectively, while matching or exceeding its accuracy
for the DNN.

Since these accuracy gains may partly arise from
differences in decision thresholds, Fig.~\ref{fig:restricted_roc}
compares the ROC curves of the three approaches at
$p_{\mathrm{del,pos}}=0.99$, focusing on the low-FPR region.
Soft voting generally provides better discrimination than
hard voting and, to a lesser extent, deterministic stripping.
For instance, at an FPR of at most $0.8\%$, soft voting
improves the TPR over deterministic stripping by $1.60\%$
and $5.20\%$ for the DNN and SVM, respectively, and by
$2.00\%$ for the SDT at an FPR of at most $2\%$.
These results suggest that the benefits of randomized
smoothing extend beyond differences in decision thresholds,
although they vary across operating points.

\noindent\textbf{Certified robustness.}
We compute the radius $r^\star$ using
Equation~\eqref{eq:pe-certified-radius} for soft voting and
Equation~\eqref{eq:pe-hard-certified-radius} for hard voting
(Appendix~\ref{app:hard-voting}), with $\alpha=0.001$.
We use $2N$ Monte Carlo samples: the first $N$ samples
to select the predicted class and the remaining $N$ samples
to compute a lower confidence bound on its expected score.
We report the median radius over the correctly classified files.

For both voting strategies, the certified radius
grows rapidly with $p_{\mathrm{del,pos}}$.
Under hard voting, all three classifiers achieve a radius
of $6{,}660$ safe byte edits at $p_{\mathrm{del,pos}}=0.9999$.
Soft voting further increases this radius by approximately
$30\%$ and $36\%$ for the DNN and SDT, respectively,
while yielding a smaller radius of $1{,}630$ edits for
the SVM in exchange for substantially higher accuracy.
Thus, although deterministic stripping provides a stronger
robustness guarantee, randomized smoothing offers a
complementary trade-off between classification performance
and certified robustness.

It is noteworthy that the PS certificate does not
imply a feature-space certified radius, as discussed in
\S\ref{subsec:ps-fs}. We leave further exploration of this
connection to future work.

\subsubsection{RQ4: Empirical Evasion Robustness}
\label{subsubsec:rq4}

To assess empirical evasion robustness, we evaluate
MAB-Malware~\cite{song2022mab}, one of the most successful
problem-space evasion attacks~\cite{zainab2026breaking},
against 500 malware PE samples.
We consider both vanilla and smoothed classifiers,
using restricted non-uniform deletion with $N=500$,
$p_{\mathrm{del,pos}}=0.99$, and $p_{\mathrm{del,neg}}=0$
for the latter, with a fixed query budget of 5 per sample.
As shown in As shown in Table~\ref{tab:empirical_robustness},
randomized smoothing substantially reduces the ASR across all
model architectures, with a reduction of approximately $50\%$
for both the SVM and SDT, while maintaining or improving
classification accuracy relative to the vanilla classifiers
(see Table~\ref{tab:restricted_full}).


\begin{table}[t]
    \centering
    \caption{Empirical evasion robustness of vanilla
    and smoothed classifiers against MAB-Malware under
    a fixed query budget of 5.}
    \label{tab:empirical_robustness}
    
    \begin{tabular}{llrr}
        \toprule
        Model & Classifier & ASR (\%) & Time (h) \\
        \midrule
        \multirow{2}{*}{DNN}
            & Vanilla  & 98.29 & 0.1460 \\
            & Smoothed & 64.81 & 44.3513 \\
        \midrule
        \multirow{2}{*}{SVM}
            & Vanilla  & 80.95 & 0.1221 \\
            & Smoothed & 39.80 & 19.1133 \\
        \midrule
        \multirow{2}{*}{SDT}
            & Vanilla  & 29.70 & 0.1209 \\
            & Smoothed & 14.29 & 25.1800 \\
        \bottomrule
    \end{tabular}
\end{table}

\subsubsection{Discussion}
\label{sec:discussion}

The results provide several insights into the design of certified robustness
for feature-engineered malware detectors. First, the smoothing distribution is
critical: although soft voting substantially improves classification
accuracy under uniform deletion, this strategy fails to generate structurally
valid variants. Non-uniform deletion, by concentrating deletions on PE-specific
mutable regions, reduces both byte- and feature-level perturbations
while improving classification accuracy and structural validity. However, validation does
not consistently improve accuracy, and the effectiveness of soft
and hard voting depends on both the smoothing configuration and the
underlying classifier architecture.

Second, the smoothing parameters behave differently. Increasing
$p_{\mathrm{del,pos}}$ increases modification but reduces the valid rate
and can degrade smoothed accuracy, particularly when validation is applied.
In contrast, reducing $p_{\mathrm{del,neg}}$
substantially increases the valid rate without necessarily improving
classification accuracy.
Preliminary experiments show that increasing the number of MC
samples from $500$ to $1000$ has little impact on classification
accuracy, suggesting that accuracy within this range is influenced
more by the smoothing distribution than by the sample count.

Third, the restricted smoothing distribution shows that PE-aware smoothing can
support formal problem-space certificates while preserving or even
improving vanilla classification accuracy. Under this setting, soft voting
generally provides better classification performance than hard voting,
particularly for the SVM and SDT. Although deterministic stripping provides
an unbounded certified radius, randomized smoothing with soft voting offers
a complementary trade-off between classification performance and certified
robustness. At $p_{\mathrm{del,pos}}=0.9999$ with $N=500$, soft voting achieves
median certified radii of $8{,}664$, $1{,}630$, and $9{,}054$ safe byte edits
for the DNN, SVM, and SDT, respectively.
The certificate thus demonstrates the feasibility of problem-space
certification for feature-engineered detectors, while highlighting the
smoothing distribution as the key factor in the strength of the guarantee;
it should not be interpreted as a feature-space certificate.

Finally, the evaluation against MAB-Malware provides
further evidence that PE-aware randomized smoothing improves
empirical evasion robustness, reducing the ASR by up $50\%$ while maintaining
classification accuracy.

\section{Limitations and Future Work}
\label{sec:limitations_future_work_Conclusion}

Our study has two main limitations that motivate directions for future work.

\noindent{\textbf{Scope of feasible perturbations and certification.}
Our non-uniform deletion strategy identifies potentially mutable regions using
PE structural information, primarily section slack and overlay. These regions
support feasible perturbations and are also targeted by many existing Windows
malware evasion attacks~\cite{zainab2026breaking,kreuk2018deceiving}, but they
do not capture the complete space of functionality-preserving PE modifications.
Our formal certificate further restricts this space to the slack
space of the last PE section and the overlay.
Extending certification to a broader range of feasible transformations
may require accounting for metadata changes outside $S(x)$.}
Feature representations invariant to such changes could provide one
possible direction for addressing this challenge.

\noindent\textbf{Computational overhead.}
The computational overhead of randomized smoothing is widely
acknowledged in prior work~\cite{cohen2019certified,huang2023rsdel}. In our setting, randomized smoothing requires repeated feature extraction and
classification of perturbed variants, introducing substantial
computational overhead. This makes smoothing during training
impractical in our experimental setting and may limit its
applicability in large-scale malware detection systems.
Future work should explore more efficient feature extraction
and adaptive MC sampling while preserving the
statistical validity of the robustness guarantees.

\section{Conclusion}
This work proposes a randomized smoothing framework for certified
feature-engineered Windows malware detection. It combines non-uniform
randomized deletion smoothing, which biases Monte Carlo perturbations toward
PE-specific mutable regions, with optional structural validation
and support for both soft and hard voting. Our results demonstrate
the importance of PE-aware smoothing for preserving classification
accuracy and achieving meaningful robustness guarantees.
Under a restricted deletion setting, we establish a formal
problem-space robustness certificate against functionality-preserving
PE modifications. Extending it to a broader space of feasible PE
modifications remains a direction for future work.


\section{Open Science}
\label{sec:open_science}

To facilitate reproducibility and further research on the certified
robustness of feature-engineered malware detectors, we make our
research artifact available through an anonymized repository:
\url{https://anonymous.4open.science/r/certified-feature-engineered-malware-detection-2279}.
The artifact includes the source code, trained models, extracted
features, and scripts and configurations for reproducing our
experiments. We refer readers to the repository for detailed
documentation and reproduction instructions. Upon acceptance,
the artifact will be publicly released.

 

\section{Ethical Considerations}
\label{sec:ethics}
This study did not involve human subjects and follows the ethical
principles of the Menlo Report~\cite{kenneally2012menlo}.
Our research aims to strengthen malware detectors against evasion
attacks. To mitigate potential risks, all experiments rely on static
analysis without executing malware samples or their perturbed variants.
Random byte deletions do not intentionally introduce new malicious
functionality, and the resulting variants are neither retained nor
distributed.

We do not redistribute the original PE binaries due to security
and potential licensing concerns; however, they can be obtained
from their original sources (\S\ref{sec:setup}) under their
respective access terms. To prevent misinterpretation of our
robustness guarantees, we clarify that our certificates
are valid under the assumptions of the considered threat model
and discuss their limitations in
\S\ref{sec:limitations_future_work_Conclusion}. 
\section*{Acknowledgments}
\label{sec:llm_usage}
 
LLMs, in particular GPT-6 Astra, were used for editorial purposes in this paper and all outputs were inspected by the authors to ensure accuracy and originality. Specifically, LLMs assisted in improving the phrasing, grammar, and readability of the text and in drafting initial versions of some prose passages, that the authors then
revised. The authors take full responsibility for the content of the paper.
 
LLMs are not part of our methodology and did not contribute research ideas. They were not used to design the framework, derive the certification proofs, design the experiments, generate or label data or analyze the results. Hence, their use introduces no limitation on the reproducibility of our findings.
 
We do not train or fine-tune any LLMs for this work and the only models we trained are
the detectors described in \S\ref{sec:setup}, using samples from public
repositories and research datasets under their respective access terms, with no
personal data was collected. Regarding the environmental footprint, all
experiments ran on a single workstation with one consumer-grade GPU
(\S\ref{sec:setup}).

\bibliographystyle{unsrt}
\bibliography{ref}

\appendices
\section{Static PE Validation Checks}
\label{app:validation-checks}

Our validation function $V$ combines parser-level
checks with explicit PE structural consistency and heuristic
checks. The implementation relies on two PE parsing libraries,
\texttt{pefile} and \texttt{LIEF}, and supports the following
configurable checks:

\begin{itemize}

\item \textbf{PE parsing.}
The file must be successfully parsed by \texttt{pefile},
including its data directories.

\item \textbf{Entry point.}
The entry-point relative virtual address (RVA) must fall
within a PE section.

\item \textbf{Section sizes.}
The raw and virtual sizes of each section must not exceed
a predefined upper bound of 200,000,000 bytes.

\item \textbf{Section bounds.}
The raw-data pointer of each section must not exceed
the file size.

\item \textbf{Data directories.}
Each non-zero data-directory address, interpreted as an
RVA, must fall within a PE section.

\item \textbf{LIEF parsing.}
The file must be successfully parsed by \texttt{LIEF},
returning a non-null parsed object.

\item \textbf{LIEF diagnostic output.}
No diagnostic output must be captured from standard
output or standard error during parsing.

\item \textbf{Section names.}
Section names must be non-empty and consist exclusively
of printable ASCII characters. Section sizes reported by
\texttt{LIEF} must also satisfy the predefined size bound.

\item \textbf{Import names.}
Imported library names must be accessible, non-empty,
consist exclusively of printable ASCII characters, and
contain at most 256 characters.

\end{itemize}

For the entry-point and data-directory checks,
an RVA is considered to fall within a section if it
belongs to the interval $[a_s, a_s+\max(r_s,v_s))$
where $a_s$, $r_s$, and $v_s$ denote the virtual
address, raw-data size, and virtual size of section $s$,
respectively.
A perturbed file is accepted by the validation
function if it passes all enabled checks. These checks
provide a practical approximation of PE structural
validity rather than a guarantee of executability or
functionality preservation.

\section{Executability Preservation under Restricted Deletion}
\label{app:executability-preservation}

The safety assumption introduced in
\S\ref{subsec:restricted_non_uniform} does not necessarily hold for
all PEs. For instance, deleting bytes from the last section's slack
space may cause its declared raw-data extent to exceed the actual
file size, while deleting overlay bytes containing the certificate
table may invalidate digital signatures. Neither case necessarily
implies a loss of executability or functionality.

To assess the practical applicability of restricted deletion,
we generate perturbed variants of the 500 malware samples used in
\S\ref{sec:experiments}, varying $p_{\mathrm{del,pos}}$ from $0.5$
to $0.9$ with $p_{\mathrm{del,neg}}=0$. We evaluate every generated
variant using Cuckoo Sandbox~\cite{cuckoo}, considering a variant
executable if it executes without crashing. The successful execution
rate decreases from approximately $78\%$ to $75\%$ as the deletion
probability increases from $0.5$ to $0.9$. These results demonstrate
that restricted deletion can preserve executability even at high
deletion probabilities. Moreover, since the actual section content
(e.g., executable code and program data) remains unchanged,
functionality may also be preserved, although successful execution
alone does not establish semantic equivalence.

\section{Details of Experimental Setup}
\label{sec:setup_appendix}

\subsection{Datasets}

We evaluate the proposed framework on a dataset of 100,000 PE files, comprising 50,000 malware and 50,000 benign samples collected from
multiple repositories, including PMML, PACKWARE~\cite{aghakhani2020malware},
the Dike dataset, and MalwareBazaar. The dataset spans 2009--2026, with sample
dates estimated from the PE COFF \emph{TimeDateStamp} after excluding
implausible values, such as future timestamps. A 1:1 malware-to-benign class
balance is maintained within each represented year, subject to sample
availability. Only samples smaller than 10~MiB are retained to bound the computational and memory costs of perturbation generation, PE validation, and feature extraction during the large-scale smoothing experiments. 
To minimize the confounding effects of temporal distribution shifts when evaluating certified adversarial robustness, the resulting dataset is partitioned into training, validation, and test sets with ratios of $80\%$, $10\%$, and $10\%$, respectively, using stratified random sampling.
For evaluating the proposed framework, we randomly selected 500 PE samples from the test set to balance evaluation coverage with the substantial computational cost of generating, validating, and extracting features from a large number of perturbed variants for each sample. All experiments were conducted on a dedicated instance equipped with an NVIDIA GeForce RTX 4080 SUPER GPU (16 GB VRAM), a 20-core Intel Core i7-14700K CPU (28 hardware threads), and 94 GB of RAM. 

\subsection{Feature Extraction and Classifiers}
Each executable is represented using the feature-engineering pipeline proposed in~\cite{joyce2025ember2024}, which extracts static features from PE files. The resulting 2,568-dimensional feature vectors are standardized using a standard scaler fitted on the training split and are used to train three classifiers with different architectures and model capacities:
\begin{itemize}
    \item a linear Support Vector Machine (SVM);
    \item a Deep Neural Network (DNN); and
    \item a Soft Decision Tree (SDT)~\cite{frosst2017distilling}.
\end{itemize}

The hyperparameter configurations are selected based on preliminary experiments on the validation set. The linear SVM is trained using an $\ell_2$-regularized hinge-loss objective with regularization parameter $C=10$. The DNN consists of two hidden layers, each containing 200 neurons, with a dropout rate of $0.2$. The network is trained using the Adam optimizer with a learning rate of $10^{-3}$. The SDT has a maximum depth of five and uses a regularization coefficient $\lambda=0.45$ to encourage balanced routing at its internal nodes. It is trained using a learning rate of $10^{-2}$, a momentum of $0.53$, and a weight decay of $10^{-5}$. At inference time, predictions are obtained from the leaf with the highest path probability. The classifiers are trained for up to 100 epochs with early stopping using a patience of five epochs.
For all three classifiers, the decision threshold is calibrated on the validation set to target a false-positive rate (FPR) of $1\%$. 

We select these classifiers to capture differences between linear, deep neural, and tree-based classification models and to evaluate whether the proposed smoothing framework behaves consistently across models with different architectures and capacities. On the clean test set, the SVM achieves an accuracy of $91.38\%$, precision of $98.84\%$, and F1-score of $90.67\%$. The DNN achieves an accuracy of $97.28\%$, precision of $98.96\%$, and F1-score of $97.23\%$. The SDT achieves an accuracy of $90.70\%$, precision of $98.94\%$, and F1-score of $89.84\%$.

\subsection{Soft-Voting Threshold Selection}
\label{subsec:soft_threshold_selection}

For smoothed classification with soft voting, we independently
determine the decision threshold for each experimental configuration.
Specifically, we apply each smoothing configuration to 500 validation
samples and construct the ROC curve using the resulting smoothed
malware scores. We first identify an anchor threshold corresponding
to the ROC operating point closest to the ideal operating point
$(\mathrm{FPR}=0,\mathrm{TPR}=1)$. We then refine this threshold to
further reduce the FPR without substantially compromising the TPR.
The selected threshold is subsequently applied to the test samples
under the same smoothing configuration. This procedure is consistent
across all experimental configurations.

\section{Complete Smoothing Design Ablation Results}
\label{sec:smoothing_design_ablation}

Tables~\ref{tab:dnn_ablation},
\ref{tab:svm_ablation}, and~\ref{tab:sdt_ablation}
present the smoothing design ablation results for the DNN,
SVM, and SDT, respectively. We report classification accuracy
for both soft and hard voting across different deletion
strategies, deletion probabilities, and validation settings,
along with vanilla classification accuracy, valid variant rate,
average deletion fraction, average feature-space $L_0$ distance, total execution time, and execution time per sample.

\begin{table*}[t]
\centering
\caption{DNN classification performance with soft and hard voting under
the deletion-strategy and validation ablation
($N=500$; $p_{\mathrm{del,neg}}=0.001$ for non-uniform
deletion settings only).
Valid rate is the fraction of variants passing PE validation;
``N/A'' denotes not applicable.
Uniform deletion without validation under hard voting corresponds to
the RS-Del baseline. Execution time is the sum of per-file elapsed
times in hours; per-file execution time is reported as mean $\pm$
standard deviation in seconds.}
\label{tab:dnn_ablation}
\setlength{\tabcolsep}{4pt}
\small
\begin{tabular}{c|c|cccccccc}
\hline
Setting & $p_{\mathrm{del,pos}}$
& \shortstack{Acc. Van.\\ (\%)}
& \shortstack{Acc. Soft\\ (\%)}
& \shortstack{Acc. Hard\\ (\%)}
& \shortstack{Valid rate\\ (\%)}
& \shortstack{Del. frac.\\ (\%)}
& Feat. $L_0$ & \shortstack{Exec. time\\ (h)} & \shortstack{Time/file\\ (s)} \\
\hline
\multirow{6}{*}{\shortstack{Uniform,\\ no val.}}
& 0.50 & 96.00 & 84.00 & 50.00 & N/A & 50.00 & 746.79 & 21.47 & $155 \pm 134$ \\
& 0.60 & 96.00 & 85.00 & 50.00 & N/A & 60.00 & 744.69 & 21.39 & $154 \pm 116$ \\
& 0.70 & 96.00 & 84.60 & 50.00 & N/A & 70.00 & 742.59 & 20.25 & $146 \pm 99$ \\
& 0.80 & 96.00 & 85.40 & 50.00 & N/A & 80.00 & 741.34 & 12.66 & $91 \pm 44$ \\
& 0.90 & 96.00 & 83.60 & 50.00 & N/A & 90.00 & 739.29 & 12.63 & $91 \pm 32$ \\
& 0.99 & 96.00 & 75.40 & 49.60 & N/A & 99.00 & 739.69 & 11.51 & $83 \pm 17$ \\
\hline
\multirow{6}{*}{\shortstack{Uniform,\\ val.}}
& 0.50 & N/A & N/A & N/A & 0.00 & 50.00 & N/A & 16.15 & $116 \pm 78$ \\
& 0.60 & N/A & N/A & N/A & 0.00 & 60.00 & N/A & 17.55 & $126 \pm 96$ \\
& 0.70 & N/A & N/A & N/A & 0.00 & 70.00 & N/A & 19.25 & $139 \pm 101$ \\
& 0.80 & N/A & N/A & N/A & 0.00 & 80.00 & N/A & 18.38 & $132 \pm 92$ \\
& 0.90 & N/A & N/A & N/A & 0.00 & 90.00 & N/A & 18.93 & $136 \pm 100$ \\
& 0.99 & N/A & N/A & N/A & 0.00 & 99.00 & N/A & 16.83 & $121 \pm 79$ \\
\hline
\multirow{6}{*}{\shortstack{Non-unif.,\\ no val.}}
& 0.50 & 96.00 & 88.60 & 92.40 & N/A & 8.83 & 676.32 & 11.99 & $86 \pm 133$ \\
& 0.60 & 96.00 & 88.60 & 92.60 & N/A & 10.58 & 676.23 & 11.63 & $84 \pm 126$ \\
& 0.70 & 96.00 & 88.40 & 93.00 & N/A & 12.33 & 676.06 & 11.19 & $81 \pm 121$ \\
& 0.80 & 96.00 & 88.60 & 93.00 & N/A & 14.08 & 676.70 & 11.05 & $80 \pm 122$ \\
& 0.90 & 96.00 & 88.60 & 93.00 & N/A & 15.83 & 676.86 & 10.59 & $76 \pm 118$ \\
& 0.99 & 96.00 & 87.60 & 92.40 & N/A & 17.40 & 676.12 & 10.16 & $73 \pm 120$ \\
\hline
\multirow{6}{*}{\shortstack{Non-unif.,\\ val.}}
& 0.50 & 95.49 & 84.88 & 92.57 & 36.91 & 8.63 & 666.64 & 6.58 & $47 \pm 74$ \\
& 0.60 & 95.48 & 84.57 & 92.02 & 35.73 & 10.34 & 668.31 & 6.57 & $47 \pm 74$ \\
& 0.70 & 95.47 & 85.07 & 92.53 & 35.36 & 12.05 & 669.51 & 6.23 & $45 \pm 70$ \\
& 0.80 & 95.47 & 85.07 & 92.27 & 34.52 & 13.76 & 671.61 & 10.81 & $78 \pm 119$ \\
& 0.90 & 95.45 & 84.76 & 91.71 & 33.40 & 15.46 & 672.91 & 10.53 & $76 \pm 115$ \\
& 0.99 & 95.45 & 82.89 & 86.10 & 30.48 & 17.00 & 676.95 & 9.86 & $71 \pm 110$ \\
\hline
\end{tabular}%
\end{table*}

\begin{table*}[t]
\centering
\caption{Linear SVM classification performance with soft and hard voting under
the deletion-strategy and validation ablation
($N=500$; $p_{\mathrm{del,neg}}=0.001$ for non-uniform
deletion settings only).
Valid rate is the fraction of variants passing PE validation;
``N/A'' denotes not applicable.
Uniform deletion without validation under hard voting corresponds to
the RS-Del baseline. Execution time is the sum of per-file elapsed
times in hours; per-file execution time is reported as mean $\pm$
standard deviation in seconds.}
\label{tab:svm_ablation}
\setlength{\tabcolsep}{4pt}
\small
\begin{tabular}{c|c|cccccccc}
\hline
Setting & $p_{\mathrm{del,pos}}$
& \shortstack{Acc. Van.\\ (\%)}
& \shortstack{Acc. Soft\\ (\%)}
& \shortstack{Acc. Hard\\ (\%)}
& \shortstack{Valid rate\\ (\%)}
& \shortstack{Del. frac.\\ (\%)}
& Feat. $L_0$ & \shortstack{Exec. time\\ (h)} & \shortstack{Time/file\\ (s)} \\
\hline
\multirow{6}{*}{\shortstack{Uniform,\\ no val.}}
& 0.50 & 91.80 & 86.00 & 50.00 & N/A & 50.00 & 746.79 & 20.05 & $144 \pm 97$ \\
& 0.60 & 91.80 & 85.00 & 50.20 & N/A & 60.00 & 744.69 & 23.14 & $167 \pm 120$ \\
& 0.70 & 91.80 & 86.40 & 50.20 & N/A & 70.00 & 742.59 & 18.11 & $130 \pm 78$ \\
& 0.80 & 91.80 & 87.20 & 50.20 & N/A & 80.00 & 741.34 & 17.35 & $125 \pm 59$ \\
& 0.90 & 91.80 & 84.20 & 50.00 & N/A & 90.00 & 739.29 & 13.36 & $96 \pm 43$ \\
& 0.99 & 91.80 & 79.20 & 50.40 & N/A & 99.00 & 739.69 & 14.30 & $103 \pm 40$ \\
\hline
\multirow{6}{*}{\shortstack{Uniform,\\ val.}}
& 0.50 & N/A & N/A & N/A & 0.00 & 50.00 & N/A & 11.02 & $79 \pm 52$ \\
& 0.60 & N/A & N/A & N/A & 0.00 & 60.00 & N/A & 6.62 & $48 \pm 30$ \\
& 0.70 & N/A & N/A & N/A & 0.00 & 70.00 & N/A & 6.53 & $47 \pm 29$ \\
& 0.80 & N/A & N/A & N/A & 0.00 & 80.00 & N/A & 6.39 & $46 \pm 28$ \\
& 0.90 & N/A & N/A & N/A & 0.00 & 90.00 & N/A & 6.37 & $46 \pm 27$ \\
& 0.99 & N/A & N/A & N/A & 0.00 & 99.00 & N/A & 6.18 & $44 \pm 26$ \\
\hline
\multirow{6}{*}{\shortstack{Non-unif.,\\ no val.}}
& 0.50 & 91.80 & 88.60 & 82.80 & N/A & 8.83 & 676.32 & 15.52 & $112 \pm 166$ \\
& 0.60 & 91.80 & 88.60 & 82.80 & N/A & 10.58 & 676.23 & 14.22 & $102 \pm 153$ \\
& 0.70 & 91.80 & 88.80 & 82.80 & N/A & 12.33 & 676.06 & 14.71 & $106 \pm 164$ \\
& 0.80 & 91.80 & 88.00 & 83.20 & N/A & 14.08 & 676.70 & 14.61 & $105 \pm 177$ \\
& 0.90 & 91.80 & 89.60 & 82.40 & N/A & 15.83 & 676.86 & 11.98 & $86 \pm 128$ \\
& 0.99 & 91.80 & 88.40 & 80.00 & N/A & 17.40 & 676.12 & 13.44 & $97 \pm 150$ \\
\hline
\multirow{6}{*}{\shortstack{Non-unif.,\\ val.}}
& 0.50 & 92.04 & 90.45 & 85.94 & 36.91 & 8.63 & 666.64 & 7.81 & $56 \pm 82$ \\
& 0.60 & 92.02 & 90.16 & 85.11 & 35.73 & 10.34 & 668.31 & 7.70 & $55 \pm 81$ \\
& 0.70 & 92.00 & 89.87 & 85.33 & 35.36 & 12.05 & 669.51 & 7.12 & $51 \pm 77$ \\
& 0.80 & 92.00 & 89.07 & 85.33 & 34.52 & 13.76 & 671.61 & 6.88 & $50 \pm 76$ \\
& 0.90 & 92.25 & 89.04 & 84.76 & 33.40 & 15.46 & 672.91 & 6.97 & $50 \pm 75$ \\
& 0.99 & 92.25 & 88.24 & 81.55 & 30.48 & 17.00 & 676.95 & 6.88 & $50 \pm 70$ \\
\hline
\end{tabular}%
\end{table*}

\begin{table*}[t]
\centering
\caption{SDT classification performance with soft and hard voting under
the deletion-strategy and validation ablation
($N=500$; $p_{\mathrm{del,neg}}=0.001$ for non-uniform
deletion settings only).
Valid rate is the fraction of variants passing PE validation;
``N/A'' denotes not applicable.
Uniform deletion without validation under hard voting corresponds to
the RS-Del baseline. Execution time is the sum of per-file elapsed
times in hours; per-file execution time is reported as mean $\pm$
standard deviation in seconds.}
\label{tab:sdt_ablation}
\setlength{\tabcolsep}{4pt}
\small
\begin{tabular}{c|c|cccccccc}
\hline
Setting & $p_{\mathrm{del,pos}}$
& \shortstack{Acc. Van.\\ (\%)}
& \shortstack{Acc. Soft\\ (\%)}
& \shortstack{Acc. Hard\\ (\%)}
& \shortstack{Valid rate\\ (\%)}
& \shortstack{Del. frac.\\ (\%)}
& Feat. $L_0$ & \shortstack{Exec. time\\ (h)} & \shortstack{Time/file\\ (s)} \\
\hline
\multirow{6}{*}{\shortstack{Uniform,\\ no val.}}
& 0.50 & 90.00 & 50.20 & 50.00 & N/A & 50.00 & 746.79 & 15.39 & $111 \pm 83$ \\
& 0.60 & 90.00 & 52.80 & 50.00 & N/A & 60.00 & 744.69 & 14.11 & $102 \pm 72$ \\
& 0.70 & 90.00 & 57.20 & 50.00 & N/A & 70.00 & 742.59 & 13.75 & $99 \pm 61$ \\
& 0.80 & 90.00 & 58.40 & 50.00 & N/A & 80.00 & 741.34 & 13.58 & $98 \pm 44$ \\
& 0.90 & 90.00 & 57.00 & 50.00 & N/A & 90.00 & 739.29 & 12.42 & $89 \pm 30$ \\
& 0.99 & 90.00 & 50.40 & 50.00 & N/A & 99.00 & 739.69 & 9.74 & $70 \pm 21$ \\
\hline
\multirow{6}{*}{\shortstack{Uniform,\\ val.}}
& 0.50 & N/A & N/A & N/A & 0.00 & 50.00 & N/A & 14.01 & $101 \pm 64$ \\
& 0.60 & N/A & N/A & N/A & 0.00 & 60.00 & N/A & 13.76 & $99 \pm 61$ \\
& 0.70 & N/A & N/A & N/A & 0.00 & 70.00 & N/A & 13.61 & $98 \pm 60$ \\
& 0.80 & N/A & N/A & N/A & 0.00 & 80.00 & N/A & 13.96 & $100 \pm 62$ \\
& 0.90 & N/A & N/A & N/A & 0.00 & 90.00 & N/A & 13.46 & $97 \pm 59$ \\
& 0.99 & N/A & N/A & N/A & 0.00 & 99.00 & N/A & 13.41 & $97 \pm 58$ \\
\hline
\multirow{6}{*}{\shortstack{Non-unif.,\\ no val.}}
& 0.50 & 90.00 & 87.80 & 90.80 & N/A & 8.83 & 676.32 & 11.83 & $85 \pm 129$ \\
& 0.60 & 90.00 & 87.80 & 91.20 & N/A & 10.58 & 676.23 & 11.49 & $83 \pm 123$ \\
& 0.70 & 90.00 & 90.20 & 91.40 & N/A & 12.33 & 676.06 & 11.04 & $80 \pm 118$ \\
& 0.80 & 90.00 & 90.20 & 90.80 & N/A & 14.08 & 676.70 & 10.71 & $77 \pm 116$ \\
& 0.90 & 90.00 & 88.80 & 90.40 & N/A & 15.83 & 676.86 & 10.39 & $75 \pm 114$ \\
& 0.99 & 90.00 & 88.40 & 90.40 & N/A & 17.40 & 676.12 & 10.05 & $72 \pm 114$ \\
\hline
\multirow{6}{*}{\shortstack{Non-unif.,\\ val.}}
& 0.50 & 89.66 & 82.76 & 87.80 & 36.91 & 8.63 & 666.64 & 5.61 & $40 \pm 61$ \\
& 0.60 & 89.63 & 82.18 & 87.50 & 35.73 & 10.34 & 668.31 & 5.47 & $39 \pm 62$ \\
& 0.70 & 89.60 & 79.73 & 86.67 & 35.36 & 12.05 & 669.51 & 6.73 & $48 \pm 75$ \\
& 0.80 & 89.60 & 81.07 & 85.87 & 34.52 & 13.76 & 671.61 & 6.55 & $47 \pm 73$ \\
& 0.90 & 89.84 & 75.67 & 84.76 & 33.40 & 15.46 & 672.91 & 6.28 & $45 \pm 71$ \\
& 0.99 & 89.84 & 84.76 & 80.48 & 30.48 & 17.00 & 676.95 & 6.33 & $46 \pm 67$ \\
\hline
\end{tabular}%
\end{table*}

\section{Sensitivity to $p_{\mathrm{del,neg}}$}
\label{app:p_del_neg_sensitivity}

Table~\ref{tab:p_del_neg_sensitivity} presents the full
accuracy and validity results for the sensitivity analysis of
$p_{\mathrm{del,neg}}$ under non-uniform deletion with validation.
Reducing $p_{\mathrm{del,neg}}$ from $0.001$ to $0.0005$
consistently increases the valid rate across all evaluated
$p_{\mathrm{del,pos}}$ values. While hard-voting accuracy
remains relatively stable, soft voting exhibits greater
sensitivity for the DNN and particularly the SDT. In contrast,
the SVM's soft-voting accuracy consistently improves.

\begin{table*}[t]
\centering
\caption{Sensitivity to $p_{\mathrm{del,neg}}$ under
non-uniform deletion with validation ($N=500$).
Classification accuracy and valid rates are reported in
percentages. Valid rate denotes the fraction of generated
variants passing PE validation.
Accuracy is computed over non-abstained samples.}
\label{tab:p_del_neg_sensitivity}
\small
\setlength{\tabcolsep}{5pt}
\begin{tabular}{cccrrrrrr}
\toprule
& & &
\multicolumn{2}{c}{DNN Acc. (\%)} &
\multicolumn{2}{c}{SVM Acc. (\%)} &
\multicolumn{2}{c}{SDT Acc. (\%)} \\
\cmidrule(lr){4-5}
\cmidrule(lr){6-7}
\cmidrule(lr){8-9}
$p_{\mathrm{del,pos}}$ &
$p_{\mathrm{del,neg}}$ &
Valid Rate (\%) &
Hard & Soft &
Hard & Soft &
Hard & Soft \\
\midrule
0.50 & 0.001  & 36.91 & 92.57 & 84.88 & 85.94 & 90.45 & 87.80 & 82.76 \\
0.50 & 0.0005 & 50.16 & 92.27 & 84.80 & 86.40 & 91.73 & 88.27 & 81.07 \\
\midrule
0.60 & 0.001  & 35.73 & 92.02 & 84.57 & 85.11 & 90.16 & 87.50 & 82.18 \\
0.60 & 0.0005 & 48.72 & 92.27 & 82.93 & 86.40 & 90.93 & 88.53 & 80.27 \\
\midrule
0.70 & 0.001  & 35.36 & 92.53 & 85.07 & 85.33 & 89.87 & 86.67 & 79.73 \\
0.70 & 0.0005 & 47.93 & 91.98 & 84.76 & 86.36 & 90.11 & 87.17 & 79.14 \\
\midrule
0.80 & 0.001  & 34.52 & 92.27 & 85.07 & 85.33 & 89.07 & 85.87 & 81.07 \\
0.80 & 0.0005 & 47.01 & 91.98 & 82.62 & 85.83 & 90.11 & 86.63 & 62.83 \\
\midrule
0.90 & 0.001  & 33.40 & 91.71 & 84.76 & 84.76 & 89.04 & 84.76 & 75.67 \\
0.90 & 0.0005 & 45.50 & 91.15 & 82.31 & 84.72 & 89.28 & 85.79 & 63.00 \\
\midrule
0.99 & 0.001  & 30.48 & 86.10 & 82.89 & 81.55 & 88.24 & 80.48 & 84.76 \\
0.99 & 0.0005 & 42.21 & 86.02 & 83.33 & 81.99 & 88.71 & 81.72 & 60.75 \\
\bottomrule
\end{tabular}
\end{table*}

\section{Complete Results under the Restricted Threat Model}
\label{app:restricted_results}

Table~\ref{tab:restricted_full} presents the complete
experimental results under the restricted threat model for
both soft and hard voting. We consider non-uniform deletion
without validation, where deletion is restricted to
PE-specific mutable regions ($p_{\mathrm{del,neg}}=0$), and
evaluate all considered deletion probabilities using $N=500$
Monte Carlo samples.

For each configuration, we report classification
accuracy and problem-space certified radius separately for
each voting strategy, along with the average deletion
fraction and average feature-space $L_0$ distance, which
are independent of the voting strategy. We also report
deterministic stripping at inference time as a baseline
for assessing the benefits of randomized smoothing.

\begin{table*}[t]
\centering
\caption{Complete results under restricted non-uniform deletion
without validation, using soft and hard voting with $N=500$
and $p_{\mathrm{del,neg}}=0$, compared with deterministic
stripping at inference time. The vanilla classifiers achieve
accuracies of $96.00\%$ (DNN), $91.80\%$ (SVM), and
$90.00\%$ (SDT). Execution time is the sum of per-file
elapsed times in hours; per-file execution time is reported
as mean $\pm$ standard deviation in seconds.}
\label{tab:restricted_full}
\setlength{\tabcolsep}{6pt}
\begin{tabular}{lccccccccc}
\toprule
\multirow{2}{*}{Model} &
\multirow{2}{*}{$p_{\mathrm{del,pos}}$} &
\multicolumn{2}{c}{Acc. (\%)} &
\multirow{2}{*}{\shortstack{Avg. del. frac.\\ (\%)}} &
\multirow{2}{*}{\shortstack{Avg. feature\\ $L_0$}} &
\multicolumn{2}{c}{PS (cert.~r.)} &
\multirow{2}{*}{\shortstack{Exec. time\\ (h)}} &
\multirow{2}{*}{\shortstack{Time/file\\ (s)}} \\
\cmidrule(lr){3-4}
\cmidrule(lr){7-8}
& & Soft & Hard & & & Soft & Hard & & \\
\midrule
\multirow{10}{*}{DNN}
& 0.50   & 96.40 & 96.00 & 7.97  & 434.69 & 0       & 0       & 10.23 & $74 \pm 113$ \\
& 0.60   & 96.40 & 96.00 & 9.56  & 434.25 & 0       & 1       & 10.70 & $77 \pm 122$ \\
& 0.70   & 96.60 & 96.20 & 11.15 & 434.05 & 1       & 1       & 9.49  & $68 \pm 112$ \\
& 0.80   & 96.60 & 96.20 & 12.75 & 433.74 & 1.5     & 2       & 9.56  & $69 \pm 109$ \\
& 0.90   & 96.20 & 96.20 & 14.34 & 433.87 & 3       & 6       & 9.36  & $67 \pm 115$ \\
& 0.99   & 95.40 & 95.60 & 15.77 & 432.56 & 51      & 66      & 10.14 & $73 \pm 129$ \\
& 0.995  & 95.20 & 95.20 & 15.85 & 432.29 & 108     & 132     & 9.42  & $68 \pm 119$ \\
& 0.999  & 94.80 & 95.00 & 15.92 & 431.84 & 852     & 665     & 9.29  & $67 \pm 122$ \\
& 0.9999 & 94.80 & 95.00 & 15.93 & 431.44 & 8{,}664 & 6{,}660 & 9.33  & $67 \pm 119$ \\
\cmidrule(lr){2-10}
& Det. stripping
& \multicolumn{2}{c}{94.80}
& 15.93 & 431.38
& \multicolumn{2}{c}{$\infty$}
& 0.03 & $0.22 \pm 0.35$ \\
\midrule
\multirow{10}{*}{SVM}
& 0.50   & 94.20 & 91.80 & 7.97  & 434.69 & 0       & 0       & 8.90 & $64 \pm 101$ \\
& 0.60   & 94.20 & 91.80 & 9.56  & 434.25 & 0       & 1       & 8.82 & $64 \pm 99$  \\
& 0.70   & 94.00 & 91.80 & 11.15 & 434.05 & 0       & 1       & 8.55 & $62 \pm 98$  \\
& 0.80   & 94.00 & 91.60 & 12.75 & 433.74 & 0       & 2       & 9.64 & $69 \pm 114$ \\
& 0.90   & 94.00 & 91.40 & 14.34 & 433.87 & 1       & 6       & 8.75 & $63 \pm 104$ \\
& 0.99   & 94.20 & 89.80 & 15.77 & 432.56 & 17      & 66      & 7.99 & $58 \pm 100$ \\
& 0.995  & 94.40 & 88.20 & 15.85 & 432.29 & 32      & 132     & 9.06 & $65 \pm 111$ \\
& 0.999  & 94.40 & 87.00 & 15.92 & 431.84 & 161.5   & 665     & 9.89 & $71 \pm 124$ \\
& 0.9999 & 94.40 & 86.20 & 15.93 & 431.44 & 1{,}630 & 6{,}660 & 8.80 & $63 \pm 109$ \\
\cmidrule(lr){2-10}
& Det. stripping
& \multicolumn{2}{c}{85.40}
& 15.93 & 431.38
& \multicolumn{2}{c}{$\infty$}
& 0.03 & $0.22 \pm 0.36$ \\
\midrule
\multirow{10}{*}{SDT}
& 0.50   & 89.40 & 89.60 & 7.97  & 434.69 & 1       & 0       & 8.63  & $62 \pm 97$  \\
& 0.60   & 89.60 & 89.60 & 9.56  & 434.25 & 2       & 1       & 8.38  & $60 \pm 94$  \\
& 0.70   & 92.20 & 89.60 & 11.15 & 434.05 & 2       & 1       & 8.18  & $59 \pm 93$  \\
& 0.80   & 89.60 & 89.80 & 12.75 & 433.74 & 4       & 2       & 7.91  & $57 \pm 91$  \\
& 0.90   & 90.00 & 90.00 & 14.34 & 433.87 & 10      & 6       & 7.63  & $55 \pm 90$  \\
& 0.99   & 93.80 & 90.00 & 15.77 & 432.56 & 91      & 66      & 10.58 & $76 \pm 125$ \\
& 0.995  & 93.40 & 90.00 & 15.85 & 432.29 & 184     & 132     & 7.38  & $53 \pm 91$  \\
& 0.999  & 93.20 & 90.00 & 15.92 & 431.84 & 922     & 665     & 7.36  & $53 \pm 91$  \\
& 0.9999 & 93.00 & 90.00 & 15.93 & 431.44 & 9{,}054 & 6{,}660 & 7.31  & $53 \pm 90$  \\
\cmidrule(lr){2-10}
& Det. stripping
& \multicolumn{2}{c}{89.80}
& 15.93 & 431.38
& \multicolumn{2}{c}{$\infty$}
& 0.03 & $0.24 \pm 0.41$ \\
\bottomrule
\end{tabular}%
\end{table*}

\section{Review of the RS-Del Certification Proof}
\label{app:rsdel}

This appendix reviews the robustness certification proof of RS-Del~\cite{huang2023rsdel}. We follow the proof structure from the original method, starting from the randomized deletion distribution, establishing the relationship between corresponding deletion outcomes through the LCS, deriving a lower bound on the smoothed class probability, and finally obtaining the certified radius. We use the notation of \S\ref{sec:overview}: $F$ denotes the base classifier (in our setting, the detector $F=h\circ\phi$), $f$ the corresponding smoothed classifier, and $x'$ an adversarial input.

\subsection{Robustness Certification Problem}

Given an input $x$ and a base classifier $F$, the goal of robustness certification is to guarantee that the prediction of the smoothed classifier remains unchanged for every adversarial input $x'$ in the Levenshtein neighborhood $\mathcal{N}_r(x)$ of radius $r$ defined in Equation~\eqref{eq:rsdel-neighborhood}:

\begin{equation}
f(x')=f(x)
\qquad
\forall x'\in\mathcal{N}_r(x).
\end{equation}

In other words, the objective is to certify that no adversary can change the prediction using at most $r$ edit operations.

RS-Del obtains this guarantee by applying randomized deletion smoothing to the input and analyzing how the resulting class probabilities change when the input is modified.

\subsection{Randomized Deletion Smoothing}

Let

\begin{equation}
x=(x_1,\ldots,x_{|x|})
\end{equation}

be an input sequence. RS-Del independently deletes each element of $x$ with probability $p_{\mathrm{del}}$ and retains it with probability $1-p_{\mathrm{del}}$. We denote the resulting distribution by $\mathcal{D}_{p_{\mathrm{del}}}(x)$, as in \S\ref{subsec:rsdel}.

Rather than representing a deletion realization by a deletion mask, RS-Del represents it by the set of retained indices. Let

\begin{equation}
E(x)=2^{\{1,\ldots,|x|\}}
\end{equation}

denote the set of all possible retained-index subsets. For $\epsilon\in E(x)$, let $G(x,\epsilon)$
denote the subsequence of $x$ consisting of the elements whose indices belong to $\epsilon$.
The probability of obtaining a particular retained-index set $\epsilon$ is

\begin{equation}
s(\epsilon,x)
=
p_{\mathrm{del}}^{|x|-|\epsilon|}
(1-p_{\mathrm{del}})^{|\epsilon|},
\label{eq:rsdel_subset_probability}
\end{equation}

which is the special case $q_i(x)=p_{\mathrm{del}}$ of the probability $s(\epsilon,x)$ used in \S\ref{subsec:pe-certified-robustness}.
Thus, the randomized deletion mechanism induces a probability distribution over all subsequences of $x$.
For a class $y$, the smoothed class probability is

\begin{equation}
p_y(x;F)
=
\Pr_{Z\sim\mathcal{D}_{p_{\mathrm{del}}}(x)}
\left[
F(Z)=y
\right].
\end{equation}

We make the dependence on the base classifier explicit because it is used in the certification argument; elsewhere, we simply write $p_y(x)$. Defining the class-$y$ mass of a retained-index set as

\begin{equation}
s(\epsilon,x;F)
=
s(\epsilon,x)\,
\mathbf{1}
\left\{
F(G(x,\epsilon))=y
\right\},
\label{eq:rsdel_class_mass}
\end{equation}

we equivalently have

\begin{equation}
p_y(x;F)
=
\sum_{\epsilon\in E(x)}
s(\epsilon,x;F).
\label{eq:rsdel_class_probability}
\end{equation}

Let $y=f(x)$ denote the predicted class for $x$. We define

\begin{equation}
\mu_y := p_y(x;F).
\label{eq:rsdel_mu}
\end{equation}

Thus, $\mu_y$ is the probability that the base classifier predicts class $y$ when $x$ is subjected to randomized deletion.

\subsection{LCS-Based Coupling of Deletion Outcomes}

\subsubsection{Longest Common Subsequence}

Consider an arbitrary adversarial input $x'$. The central idea of the RS-Del proof is to identify deletion outcomes of $x$ and $x'$ that produce exactly the same subsequence. This allows their probability masses to be related.

Let $z^\star$
be a longest common subsequence (LCS) of $x$ and $x'$, and let $\epsilon^\star\in E(x)$ and
$\epsilon'^\star\in E(x')$ denote the corresponding retained-index sets such that

\begin{equation}
G(x,\epsilon^\star)
=
G(x',\epsilon'^\star)
=
z^\star.
\label{eq:rsdel_lcs}
\end{equation}

The proof does not consider only this single pair of deletion realizations. Every subset of $\epsilon^\star$ corresponds to a subset of $\epsilon'^\star$ that produces exactly the same subsequence.

Let $m:2^{\epsilon^\star}\to2^{\epsilon'^\star}$ denote the bijection on index sets induced by matching each position of $z^\star$ in $x$ to its corresponding position in $x'$. For a subset $\epsilon\subseteq\epsilon^\star$, let

\begin{equation}
\epsilon'=m(\epsilon)\subseteq\epsilon'^\star.
\end{equation}

Then,

\begin{equation}
G(x',\epsilon')
=
G(x,\epsilon).
\label{eq:rsdel_corresponding_subsequence}
\end{equation}

Because $m$ is induced by a bijection between corresponding LCS positions,

\begin{equation}
|\epsilon'|=|\epsilon|.
\label{eq:rsdel_equal_retained_size}
\end{equation}

This equality is crucial because it causes the probability factors associated with retaining the common elements to cancel when the two deletion probabilities are compared.

\subsubsection{Lemma: Probability Ratio for Corresponding Outcomes}

For corresponding deletion outcomes $\epsilon$ and $\epsilon'=m(\epsilon)$, their probabilities are

\begin{equation}
s(\epsilon,x)
=
p_{\mathrm{del}}^{|x|-|\epsilon|}
(1-p_{\mathrm{del}})^{|\epsilon|}
\end{equation}

and

\begin{equation}
s(\epsilon',x')
=
p_{\mathrm{del}}^{|x'|-|\epsilon'|}
(1-p_{\mathrm{del}})^{|\epsilon'|}.
\end{equation}

Using $|\epsilon'|=|\epsilon|$, the ratio becomes

\begin{align}
\frac{
s(\epsilon',x')
}{
s(\epsilon,x)
}
&=
\frac{
p_{\mathrm{del}}^{|x'|-|\epsilon'|}
(1-p_{\mathrm{del}})^{|\epsilon'|}
}{
p_{\mathrm{del}}^{|x|-|\epsilon|}
(1-p_{\mathrm{del}})^{|\epsilon|}
}
\\
&=
p_{\mathrm{del}}^{|x'|-|x|}.
\end{align}

Therefore,

\begin{equation}
s(\epsilon',x')
=
p_{\mathrm{del}}^{|x'|-|x|}
s(\epsilon,x).
\label{eq:rsdel_probability_ratio}
\end{equation}

Since $G(x',\epsilon')=G(x,\epsilon)$, the base classifier returns the same class on both outcomes, and the same relationship holds for the class-$y$ masses of Equation~\eqref{eq:rsdel_class_mass}:

\begin{equation}
s(\epsilon',x';F)
=
p_{\mathrm{del}}^{|x'|-|x|}
s(\epsilon,x;F).
\label{eq:rsdel_class_mass_ratio}
\end{equation}

Equation~\eqref{eq:rsdel_probability_ratio} is the key probability relationship used in the RS-Del certification proof. Lemma~\ref{lem:pe-equivalent-outcomes} generalizes it to the restricted non-uniform deletion distribution.

\subsection{Lower Bound on the Adversarial Class Probability}

We now use the paired deletion realizations to derive a lower bound on the class-$y$ probability at $x'$.

The class-$y$ probability at $x'$ can be decomposed into paired and unpaired retained-index sets:

\begin{align}
p_y(x';F)
={}&
\sum_{\epsilon'\subseteq\epsilon'^\star}
s(\epsilon',x';F)
+
\sum_{\epsilon'\not\subseteq\epsilon'^\star}
s(\epsilon',x';F).
\end{align}

Since the second sum is non-negative,

\begin{equation}
p_y(x';F)
\geq
\sum_{\epsilon'\subseteq\epsilon'^\star}
s(\epsilon',x';F).
\end{equation}

Using the probability relationship in Equation~\eqref{eq:rsdel_class_mass_ratio} and the bijection $m$ gives

\begin{equation}
p_y(x';F)
\geq
p_{\mathrm{del}}^{|x'|-|x|}
\sum_{\epsilon\subseteq\epsilon^\star}
s(\epsilon,x;F).
\label{eq:rsdel_paired_mass}
\end{equation}

From the definition of $\mu_y$,

\begin{equation}
\mu_y
=
\sum_{\epsilon\in E(x)}
s(\epsilon,x;F).
\end{equation}

Hence,

\begin{equation}
\sum_{\epsilon\subseteq\epsilon^\star}
s(\epsilon,x;F)
=
\mu_y
-
\sum_{\epsilon\not\subseteq\epsilon^\star}
s(\epsilon,x;F).
\end{equation}

Substituting this expression into Equation~\eqref{eq:rsdel_paired_mass} gives

\begin{equation}
p_y(x';F)
\geq
p_{\mathrm{del}}^{|x'|-|x|}
\left(
\mu_y
-
\sum_{\epsilon\not\subseteq\epsilon^\star}
s(\epsilon,x;F)
\right).
\label{eq:rsdel_before_unpaired_bound}
\end{equation}

It remains to bound the unpaired mass. Since the classifier indicator is at most one,

\begin{equation}
s(\epsilon,x;F)
\leq
s(\epsilon,x).
\end{equation}

Moreover, $\epsilon\subseteq\epsilon^\star$ holds exactly when the $|x|-|\epsilon^\star|$ elements of $x$ outside the LCS are all deleted. Therefore,

\begin{equation}
\sum_{\epsilon\not\subseteq\epsilon^\star}
s(\epsilon,x;F)
\leq
\sum_{\epsilon\not\subseteq\epsilon^\star}
s(\epsilon,x)
=
1-
p_{\mathrm{del}}^{|x|-|\epsilon^\star|}.
\end{equation}

Substituting this bound into Equation~\eqref{eq:rsdel_before_unpaired_bound} yields

\begin{equation}
p_y(x';F)
\geq
p_{\mathrm{del}}^{|x'|-|x|}
\left(
\mu_y-1+
p_{\mathrm{del}}^{|x|-|\epsilon^\star|}
\right).
\label{eq:rsdel_theorem5}
\end{equation}

Because $\epsilon^\star$ represents the positions of $x$ that belong to the LCS,

\begin{equation}
|\epsilon^\star|=|z^\star|.
\end{equation}

The LCS distance is defined as

\begin{equation}
d_{\mathrm{LCS}}(x,x')
=
|x|+|x'|-2|z^\star|.
\label{eq:lcs_distance}
\end{equation}

Therefore,

\begin{equation}
|x|-|z^\star|
=
\frac{1}{2}
\left(
d_{\mathrm{LCS}}(x,x')
+
|x|-|x'|
\right).
\label{eq:lcs_exponent}
\end{equation}

Using Equation~\eqref{eq:lcs_exponent}, the lower bound in Equation~\eqref{eq:rsdel_theorem5} can equivalently be written as

\begin{equation}
p_y(x';F)
\geq
p_{\mathrm{del}}^{|x'|-|x|}
\left(
\mu_y-1+
p_{\mathrm{del}}^{
\frac{1}{2}
\left(
d_{\mathrm{LCS}}(x,x')
+
|x|-|x'|
\right)}
\right).
\label{eq:rsdel_lcs_bound}
\end{equation}

\subsection{Removing Dependence on the Base Classifier}

The preceding bound is derived for a fixed adversarial input $x'$ and a fixed base classifier $F$. However, the certification procedure does not assume knowledge of the complete behavior of $F$. Instead, it relies on the observed smoothed class probability $\mu_y$.

We therefore define the set of base classifiers that are consistent with the observed probability:

\begin{equation}
\mathcal{F}(x,\mu_y)
=
\left\{
\tilde{F}:
p_y(x;\tilde{F})=\mu_y
\right\}.
\label{eq:rsdel_classifier_set}
\end{equation}

The worst-case class-$y$ probability at $x'$ is then

\begin{equation}
\rho(x,x',\mu_y)
=
\min_{\tilde{F}\in\mathcal{F}(x,\mu_y)}
p_y(x';\tilde{F}).
\label{eq:rsdel_rho}
\end{equation}

The purpose of this minimization is to obtain a guarantee that does not depend on the unknown detailed behavior of the base classifier. If a lower bound holds for the minimum over all base classifiers consistent with $\mu_y$, then it also holds for the actual base classifier $F$.

Since the right-hand side of Equation~\eqref{eq:rsdel_lcs_bound} depends on the base classifier only through $\mu_y$, it holds for every $\tilde{F}\in\mathcal{F}(x,\mu_y)$ and is therefore a tractable lower bound on $\rho(x,x',\mu_y)$.

\subsection{Expressing the Bound in Terms of Edit Operations}

The preceding bound is expressed in terms of sequence lengths and the LCS distance. To analyze a Levenshtein neighborhood, it is convenient to express the same quantities in terms of elementary edit operations.

As in \S\ref{subsec:pe-certified-robustness}, let $n_{\mathrm{ins}}$, $n_{\mathrm{del}}$, and $n_{\mathrm{sub}}$ denote the numbers of insertions, deletions, and substitutions, respectively, in an edit sequence transforming $x$ into $x'$. The elements of $x$ that are neither deleted nor substituted form a common subsequence of $x$ and $x'$ of length at least $|x|-n_{\mathrm{del}}-n_{\mathrm{sub}}$. Hence,

\begin{equation}
|x|-|z^\star|
\leq
n_{\mathrm{del}}+n_{\mathrm{sub}},
\end{equation}

with equality when this common subsequence is an LCS, and

\begin{equation}
|x'|-|x|
=
n_{\mathrm{ins}}-n_{\mathrm{del}}.
\end{equation}

Since the right-hand side of Equation~\eqref{eq:rsdel_theorem5} is non-increasing in $|x|-|\epsilon^\star|=|x|-|z^\star|$, the lower bound becomes

\begin{equation}
p_y(x';F)
\geq
p_{\mathrm{del}}^{n_{\mathrm{ins}}-n_{\mathrm{del}}}
\left(
\mu_y-1+
p_{\mathrm{del}}^{n_{\mathrm{del}}+n_{\mathrm{sub}}}
\right).
\label{eq:rsdel_edit_bound}
\end{equation}

The direction of the edit sequence is important: the signs of $n_{\mathrm{ins}}$ and $n_{\mathrm{del}}$ depend on whether the edit counts are defined from $x$ to $x'$ or from $x'$ to $x$. We count edits from $x$ to $x'$, as in \S\ref{subsec:pe-certified-robustness}, so that Equation~\eqref{eq:rsdel_edit_bound} coincides with Equation~\eqref{eq:pe-fixed-input-bound} with $p_{\mathrm{del,pos}}$ replaced by $p_{\mathrm{del}}$.

\subsection{Minimization over the Levenshtein Neighborhood}

We now minimize the lower bound in Equation~\eqref{eq:rsdel_edit_bound} over the Levenshtein neighborhood $\mathcal{N}_r(x)$. Let the total number of edits be bounded by $r$:

\begin{equation}
n_{\mathrm{ins}}+n_{\mathrm{del}}+n_{\mathrm{sub}}\leq r.
\end{equation}

Following the RS-Del derivation, we consider the boundary corresponding to $r$ edits and eliminate $n_{\mathrm{sub}}$ using

\begin{equation}
n_{\mathrm{sub}}
=
r-n_{\mathrm{ins}}-n_{\mathrm{del}}.
\end{equation}

This gives the following minimization problem:

\begin{equation}
\min_{n_{\mathrm{ins}},n_{\mathrm{del}}\in\mathbb{N}_0}
\psi(n_{\mathrm{ins}},n_{\mathrm{del}})
\end{equation}

subject to

\begin{equation}
0\leq
n_{\mathrm{ins}}+n_{\mathrm{del}}
\leq r,
\end{equation}

where

\begin{equation}
\psi(n_{\mathrm{ins}},n_{\mathrm{del}})
=
p_{\mathrm{del}}^{n_{\mathrm{ins}}-n_{\mathrm{del}}}
\left(
\mu_y-1+
p_{\mathrm{del}}^{r-n_{\mathrm{ins}}}
\right).
\label{eq:rsdel_psi}
\end{equation}

Following the RS-Del proof, $\psi$ is shown to be monotonically increasing in both $n_{\mathrm{ins}}$ and $n_{\mathrm{del}}$. First, increasing $n_{\mathrm{del}}$ by one gives

\begin{equation}
\frac{
\psi(n_{\mathrm{ins}},n_{\mathrm{del}}+1)
}{
\psi(n_{\mathrm{ins}},n_{\mathrm{del}})
}
=
\frac{1}{p_{\mathrm{del}}}
\geq 1,
\end{equation}

because

\begin{equation}
0<p_{\mathrm{del}}<1.
\end{equation}

Similarly, increasing $n_{\mathrm{ins}}$ by one gives

\begin{equation}
\frac{
\psi(n_{\mathrm{ins}}+1,n_{\mathrm{del}})
}{
\psi(n_{\mathrm{ins}},n_{\mathrm{del}})
}
=
\frac{
(\mu_y-1)p_{\mathrm{del}}^{n_{\mathrm{ins}}+1}
+
p_{\mathrm{del}}^r
}{
(\mu_y-1)p_{\mathrm{del}}^{n_{\mathrm{ins}}}
+
p_{\mathrm{del}}^r
}
\geq 1,
\end{equation}

under the positivity conditions considered in the RS-Del derivation.

Therefore, the minimum is attained at

\begin{equation}
n_{\mathrm{ins}}^\star=0,
\qquad
n_{\mathrm{del}}^\star=0,
\end{equation}

and hence $n_{\mathrm{sub}}^\star=r$.
Substituting these values into the bound gives

\begin{equation}
\min_{x'\in\mathcal{N}_r(x)}
\rho(x,x',\mu_y)
\geq
\mu_y-1+p_{\mathrm{del}}^r.
\label{eq:rsdel_final_bound}
\end{equation}

Consequently, for every adversarial input $x'\in\mathcal{N}_r(x)$, we obtain

\begin{equation}
p_y(x';F)
\geq
\mu_y-1+p_{\mathrm{del}}^r,
\label{eq:rsdel_theorem7}
\end{equation}

which is the bound stated in Equation~\eqref{eq:rsdel-uniform-bound}.

\subsection{From the Probability Bound to the Certified Radius}

We allow class-specific decision thresholds $\eta=(\eta_y)_{y\in\mathcal{Y}}$, so that the smoothed classifier predicts
\begin{equation}
f(x)=\arg\max_{y\in\mathcal{Y}}\left\{p_y(x;F)-\eta_y\right\};
\end{equation}
with equal thresholds, this is the $\arg\max$ rule of Equation~\eqref{eq:rs-smoothed-classifier} in \S\ref{subsec:randomized-smoothing}. Let $\nu_y(\eta)$ denote the threshold that $p_y$ must strictly exceed for $f$ to predict $y$. A radius $r$ is certified whenever

\begin{equation}
\mu_y-1+p_{\mathrm{del}}^r
>
\nu_y(\eta).
\label{eq:rsdel_cert_condition}
\end{equation}

Rearranging gives

\begin{equation}
p_{\mathrm{del}}^r
>
1+\nu_y(\eta)-\mu_y.
\end{equation}

Since $0<p_{\mathrm{del}}<1$, we have $\log(p_{\mathrm{del}})<0$.
Taking logarithms and dividing by $\log(p_{\mathrm{del}})$ reverses the inequality:

\begin{equation}
r
<
\frac{
\log\left(
1+\nu_y(\eta)-\mu_y
\right)
}{
\log(p_{\mathrm{del}})
}.
\end{equation}

Thus, the certified radius, i.e., the largest integer satisfying Equation~\eqref{eq:rsdel_cert_condition}, is

\begin{equation}
r^\star
=
\left\lceil
\frac{
\log\left(
1+\nu_y(\eta)-\mu_y
\right)
}{
\log(p_{\mathrm{del}})
}
\right\rceil
-1.
\label{eq:rsdel_certified_radius}
\end{equation}

It differs from $\lfloor\cdot\rfloor$ of the same ratio only when the ratio is an integer, i.e., when the bound equals the threshold exactly.

\subsection{Binary Classification}

For binary classification, $f$ predicts $y$ if and only if $p_y-\eta_y>1-p_y-\eta_{1-y}$, so that $\nu_y(\eta)=\frac{1}{2}(1+\eta_y-\eta_{1-y})$.With equal decision thresholds, as in \lorenzo{\S\ref{subsec:rsdel}},

\begin{equation}
\nu_y(\eta)=\frac{1}{2}.
\end{equation}

The certification condition therefore becomes Equation~\eqref{eq:rsdel-cert-condition},

\begin{equation}
\mu_y-1+p_{\mathrm{del}}^r
>
\frac{1}{2}.
\end{equation}

Equivalently,

\begin{equation}
p_{\mathrm{del}}^r
>
\frac{3}{2}-\mu_y.
\end{equation}

Hence, the certified radius is

\begin{equation}
r^\star
=
\left\lceil
\frac{
\log\left(
\frac{3}{2}-\mu_y
\right)
}{
\log(p_{\mathrm{del}})
}
\right\rceil
-1.
\label{eq:rsdel_binary_radius}
\end{equation}

\subsection{Monte Carlo Estimation of the Smoothed Probability}

In practice, $\mu_y$ is generally not computed exactly because the number of possible retained-index sets is exponential in the input length. RS-Del therefore estimates the smoothed class probability using MC sampling. Given $N$ independent samples $Z_1,\ldots,Z_N\sim\mathcal{D}_{p_{\mathrm{del}}}(x)$, let $K_y=\sum_{j=1}^N\mathbf{1}\{F(Z_j)=y\}$ and let
\begin{equation}
\underline{\mu}_y=\operatorname{BinomLCB}(K_y,N,\alpha)
\end{equation}
denote a one-sided lower confidence bound on $\mu_y$ with confidence level $1-\alpha$.

Because the certification bound is monotonically increasing in $\mu_y$, replacing $\mu_y$ by its lower confidence bound yields, with probability at least $1-\alpha$, the conservative bound

\begin{equation}
p_y(x';F)
\geq
\underline{\mu}_y-1+p_{\mathrm{del}}^r
\qquad
\forall x'\in\mathcal{N}_r(x).
\label{eq:rsdel_mc_bound}
\end{equation}

The certified radius is therefore computed using $\underline{\mu}_y$ in place of the unknown exact probability $\mu_y$. The resulting certificate holds with the prescribed statistical confidence.
\section{Computing Validation-Aware Smoothed Prediction and Validity Ratio}
\label{app:algorithm1}

Algorithm~\ref{alg:validation} computes the validation-aware smoothed
prediction by averaging the malware scores of accepted variants and
the validity ratio as their proportion among all generated samples.
If no variant passes validation, the procedure abstains ($\bot$).

\begin{algorithm}[t]
\caption{Validation-aware Monte Carlo Estimation}
\label{alg:validation}
\begin{algorithmic}[1]

\REQUIRE Executable $x$, malware scoring function $\sigma$, deletion distribution $Q_x$, validation function $V$, number of samples $N$, decision threshold $\theta$.

\ENSURE Smoothed prediction $g_{\mathrm{val}}(x)$, validity ratio $\gamma_v(x)$

\STATE $N_{\mathrm{valid}}\leftarrow0$
\STATE $T\leftarrow0$

\FOR{$i=1,\ldots,N$}
\STATE Sample $Z_i\sim Q_x$
\IF{$V(Z_i)=1$}
\STATE $N_{\mathrm{valid}}\leftarrow N_{\mathrm{valid}}+1$
\STATE $T\leftarrow T+\sigma(Z_i)$
\ENDIF
\ENDFOR

\STATE $\gamma_v(x)\leftarrow N_{\mathrm{valid}}/N$

\IF{$N_{\mathrm{valid}}=0$}
\RETURN $\bot,\gamma_v(x)$
\ENDIF

\STATE $\widehat{p}^{\,\mathrm{val}}_1(x) \leftarrow T/N_{\mathrm{valid}}$

\STATE $g_{\mathrm{val}}(x)\leftarrow \mathbf{1}\{\widehat{p}^{\,\mathrm{val}}_1(x)\geq\theta\}$

\RETURN $g_{\mathrm{val}}(x),\gamma_v(x)$

\end{algorithmic}
\end{algorithm}
\section{Proofs of the Certification Results}
\label{app:certification-proofs}

This appendix contains the proofs of the results stated in \S\ref{subsec:fromal_proof_restricted} and \S\ref{subsec:pe-certified-robustness}. We use the notation of those sections. In particular, $Q_x$ is the restricted deletion distribution of Equation~\eqref{eq:restricted-deletion}, $S_{\mathrm{restrict}}(x)=\{t(x),\ldots,|x|\}$ is the editable suffix of $x$ (Equation~\eqref{eq:editable-suffix}), and, for an admissible alignment of $x$ and $x'$, $z$ is the sequence of matched bytes, $\epsilon^\star$ and $\epsilon'^\star$ are its index sets in $x$ and $x'$, and $a$ and $b$ are the numbers of unmatched bytes of Equation~\eqref{eq:pe-unmatched-counts}.

\subsection{Proof of Lemma~\ref{lem:safe-edits}}
\label{app:proof-safe-edits}

\begin{proof}[Proof of Lemma~\ref{lem:safe-edits}]
A safe edit acts at a position $i\ge t(x)$, so the first $t(x)-1$ bytes,
including the section table, are copied unchanged and at the same offsets;
hence $t(x')=t(x)$, proving (i). For (ii), protected bytes keep their offsets
by (i). A byte of the editable region at position $j$ moves by at most one
position; it moves to $j-1$ only if a byte at some $i$ with $t(x)\le i<j$ is
deleted, so it stays at a position $\ge t(x)=t(x')$. Inserted and substituted
bytes occupy a position $i\ge t(x')$. For (iii), each safe edit preserves structural
validity and semantics, and by (i) the editable suffix starts at the same offset in every intermediate file; the claim follows by induction.
\end{proof}

\subsection{Proof of Lemma~\ref{lem:pe-equivalent-outcomes}}
\label{app:proof-equivalent-outcomes}

\begin{proof}[Proof of Lemma~\ref{lem:pe-equivalent-outcomes}]
Let $m:2^{\epsilon^\star}\to2^{\epsilon'^\star}$ be the bijection on index sets
induced by matching each position of $z$ in $x$ to its aligned position in
$x'$. Since the alignment preserves the order of the matched bytes and matched
bytes have equal values, $G(x,\epsilon)=G(x',m(\epsilon))$ for every
$\epsilon\subseteq\epsilon^\star$. By
Equation~\eqref{eq:pe-membership-preservation}, matched bytes also have equal
deletion probabilities, so their factors in $s(\epsilon,x)$ and
$s(m(\epsilon),x')$ have a common product $C_\epsilon$. The
unmatched bytes lie in the editable regions and must all be deleted, each
with probability $p_{\mathrm{del,pos}}$, hence
$s(\epsilon,x)=p_{\mathrm{del,pos}}^aC_\epsilon$ and
$s(m(\epsilon),x')=p_{\mathrm{del,pos}}^bC_\epsilon$.
\end{proof}

\subsection{Proof of Theorem~\ref{thm:pe-fixed-input}}
\label{app:proof-fixed-input}

\begin{proof}[Proof of Theorem~\ref{thm:pe-fixed-input}]
Starting from Equation~\eqref{eq:pe-smoothed-score-sum}, we keep only the
outcomes of $x'$ whose retained-index sets satisfy
$\epsilon'\subseteq\epsilon'^\star$, which is valid since
$\sigma_y\ge0$, and apply Lemma~\ref{lem:pe-equivalent-outcomes}, under which
paired outcomes yield the same file and hence the same score:
\begin{align}
p_y(x')
&\ge\sum_{\substack{\epsilon'\subseteq\epsilon'^\star\\s(\epsilon',x')>0}}
s(\epsilon',x')\,\sigma_y(G(x',\epsilon'))\\
&=p_{\mathrm{del,pos}}^{b-a}\sum_{\substack{\epsilon\subseteq\epsilon^\star\\s(\epsilon,x)>0}}
s(\epsilon,x)\,\sigma_y(G(x,\epsilon)).
\end{align}
The event $\epsilon\subseteq\epsilon^\star$ requires deleting the $a$
unmatched bytes of $x$. Since they all lie in $S_{\mathrm{restrict}}(x)$, this
event has probability $p_{\mathrm{del,pos}}^a$, with no $p_{\mathrm{del,neg}}$
factor. The remaining outcomes of $x$ have total probability
$1-p_{\mathrm{del,pos}}^a$ and, since $\sigma_y\le1$, contribute at most this
amount to $\mu_y$, so the last sum is at least
$\mu_y-(1-p_{\mathrm{del,pos}}^a)$. Together with the trivial bound
$p_y(x')\ge0$, this gives the first form of
Equation~\eqref{eq:pe-fixed-input-bound}. The second form follows from
Equation~\eqref{eq:pe-unmatched-counts}.
\end{proof}

\subsection{Proof of Theorem~\ref{thm:pe-radius-bound}}
\label{app:proof-radius-bound}

\begin{proof}[Proof of Theorem~\ref{thm:pe-radius-bound}]
Take the alignment induced by at most $r$ safe edits, so that $a,b\le r$, and
assume $\mu_y-1+p_{\mathrm{del,pos}}^r>0$, the claim being trivial otherwise.
If $b<a$, then $p_{\mathrm{del,pos}}^{b-a}\ge1$ and
$\mu_y-1+p_{\mathrm{del,pos}}^a\ge\mu_y-1+p_{\mathrm{del,pos}}^r>0$. If
$b\ge a$, then
$p_{\mathrm{del,pos}}^{b-a}(\mu_y-1+p_{\mathrm{del,pos}}^a)=p_{\mathrm{del,pos}}^b-(1-\mu_y)p_{\mathrm{del,pos}}^{b-a}\ge p_{\mathrm{del,pos}}^r-(1-\mu_y)$.
In both cases, Theorem~\ref{thm:pe-fixed-input} gives the claim.
\end{proof}

\subsection{Hard-Voting Specialization under Restricted Deletion}
\label{app:hard-voting}

Under the restricted distribution $Q_x$ and the safety assumption of
\S\ref{subsec:fromal_proof_restricted}, hard voting is recovered by setting
$\sigma_y(z)=\mathbf{1}\{F(z)=y\}$ in the soft-voting proof. Then
$\mu_y=p_y(x)=\Pr_{Z\sim Q_x}[F(Z)=y]$, and, since these scores lie in
$[0,1]$, Theorem~\ref{thm:pe-radius-bound} gives
\begin{equation*}
p_y(x')\ge\max\{0,\mu_y-1+p_{\mathrm{del,pos}}^r\},
\quad x'\in\mathcal{A}^{\mathrm{safe}}_r(x).
\end{equation*}
Relative to the original RS-Del argument, protected bytes are never
deleted, and the common subsequence comes from a safe-edit alignment,
which preserves the deletion probabilities of matched bytes. The paired
outcomes therefore satisfy Lemma~\ref{lem:pe-equivalent-outcomes}, and
the remaining proof follows with class indicators in place of scores.

For majority voting ($\theta=1/2$), as in RS-Del, we select the candidate
class $y$ on $N_0$ separate samples, draw $N$ independent
samples $Z_j\sim Q_x$, and compute a one-sided lower confidence bound
$\underline\mu_y=\operatorname{BinomLCB}(K_y,N,\alpha)$ on $\mu_y$, where
$K_y=\sum_{j=1}^{N}\mathbf{1}\{F(Z_j)=y\}$. On the event
$\underline\mu_y\le\mu_y$, which has probability at least $1-\alpha$,
Theorem~\ref{thm:pe-radius-bound} holds for all radii simultaneously, and
$f(x')=y$ for every $x'\in\mathcal{A}^{\mathrm{safe}}_{r^\star}(x)$, where
\begin{equation}
r^\star=
\left\lceil\frac{\log(3/2-\underline\mu_y)}{\log p_{\mathrm{del,pos}}}\right\rceil-1
\label{eq:pe-hard-certified-radius}
\end{equation}
is the largest integer satisfying $\underline\mu_y-1+p_{\mathrm{del,pos}}^{r}>1/2$. If
$\underline\mu_y\le1/2$, the procedure abstains.

\section{A Probabilistic Bridge between Problem-Space and Feature-Space Certificates}
\label{app:ps-fs}

This appendix complements \S\ref{subsec:ps-fs}. The only valid link is one-directional: a feature-space method that certifies radius $\varepsilon\ge\Delta_r(x)$ for the base detector also covers our threat model at radius $r$, but not vice versa. Since $\Delta_r(x)$ is moreover generally intractable to compute, we state robustness in problem space, where the threat model is defined, and relate it to the feature space through $\mathcal{R}_{\phi}(x,r)$ and the bridge below.

\noindent{\textbf{A probabilistic bridge.}}
Instead of bounding $\Delta_r(x)$, we bound how far the smoothing distribution spreads in feature space, uniformly over the certified neighborhood. For fixed $x$ and $\varepsilon$, let

\begin{equation*}
C_\varepsilon^x(z)
=
\mathbf{1}
\left\{
d_{\mathrm{FS}}
\left(
\phi(z),
\phi(x)
\right)
\le
\varepsilon
\right\}.
\end{equation*}

Theorem~\ref{thm:pe-radius-bound} depends on the base detector only through the class score $\sigma_y(G(x,\epsilon))\in[0,1]$, so it holds for any deterministic function of the retained subsequence with values in $[0,1]$, in particular for any predicate, with $\mu_y$ replaced by the expectation of that function under $Q_x$. Applying it to $C_\varepsilon^x$, with $k_\varepsilon=\sum_{j=1}^{N}C_\varepsilon^x(Z_j)$ computed on the certification samples, gives

\begin{equation*}
\underline{s}_\varepsilon(r)
=
\max
\left\{
0,\
\operatorname{BinomLCB}(k_\varepsilon,N,\alpha)-1+p_{\mathrm{del,pos}}^r
\right\}
\end{equation*}
such that, with probability at least $1-\alpha$, $\Pr[d_{\mathrm{FS}}(\phi(Z_{x'}),\phi(x))\le\varepsilon]\ge\underline{s}_\varepsilon(r)$ for every $x'\in\mathcal{A}^{\mathrm{safe}}_r(x)$, where $Z_{x'}\sim Q_{x'}$. Under the safety assumption, these draws result from safe deletions and require no validation filtering (Lemma~\ref{lem:safe-edits}). For a target probability $\tau$, we define

\begin{align*}
r_{\mathrm{bridge}}(x,\varepsilon,\tau)
&=
\max
\left\{
r:
\underline{s}_\varepsilon(r)
\ge
\tau
\right\},
\\
\varepsilon_{\mathrm{bridge}}(x,r,\tau)
&=
\inf
\left\{
\varepsilon:
\underline{s}_\varepsilon(r)
\ge
\tau
\right\}.
\end{align*}

The first is a problem-space radius, counted in safe edits, and the second a feature-space radius, measured with $d_{\mathrm{FS}}$. They describe the same relation from opposite sides: on the same samples, $\varepsilon_{\mathrm{bridge}}(x,r,\tau)\le\varepsilon$ if and only if $r\le r_{\mathrm{bridge}}(x,\varepsilon,\tau)$.

\noindent{\textbf{Interpretation.}}
The reachable set $\mathcal{R}_{\phi}(x,r)$ gives the exact geometric meaning of a problem-space certificate in feature space. The bridge quantities provide a statistical summary of this relationship when the reachable set cannot be characterized explicitly. They do not certify robustness over the entire feature-space ball of radius $\varepsilon$; they certify that the smoothing distribution of every certified adversarial input remains within that radius with probability at least $\tau$.

\end{document}